\PassOptionsToPackage{hyperfootnotes=false}{hyperref}
\documentclass{article}
\usepackage{microtype}
\usepackage{graphicx}
\usepackage{subcaption}
\usepackage{booktabs}
\usepackage{hyperref}

\usepackage{amsmath,amssymb,amsfonts}
\usepackage{multirow,array}
\usepackage{xurl}
\usepackage{placeins}
\usepackage{tabularx}

\usepackage[preprint]{icml2027}

\icmltitlerunning{Unlocking Pretrained Optimizers for Constrained Black-Box Optimization}

\usepackage{etoolbox}

\makeatletter
\patchcmd{\printAffiliationsAndNotice}
  {{\bf AUTHORERR: Missing \textbackslash{}icmlcorrespondingauthor.}}
  {}
  {}
  {\PackageWarning{icml}{Correspondence patch failed}}
\makeatother

\begin{document}
\twocolumn[
\icmltitle{Unlocking Pretrained Optimizers for Constrained Black-Box Optimization}

\begin{icmlauthorlist}
    \icmlauthor{Yan Zhuang}{polyu}
    \icmlauthor{Xingyu Wu}{polyu}
    \icmlauthor{Kay Chen Tan}{polyu}
\end{icmlauthorlist}

\icmlaffiliation{polyu}{Department of Data Science and Artificial Intelligence, The Hong Kong Polytechnic University, Hong Kong SAR, China}

\icmlkeywords{Learning to Optimize, Constrained Optimization, Evolutionary Computation, Policy Adaptation}

\vskip 0.3in
]
\printAffiliationsAndNotice{}

\begin{abstract}
Pretrained optimizers generalize across diverse objective landscapes, yet functional constraints can change the requirements of effective search even for a fixed objective. Learning to coordinate objective improvement with feasibility exploration requires pretraining across diverse objective-constraint interactions. Yet pretrained optimizers may already possess effective search strategies for states they struggle to reach independently. We propose \textbf{POTA}, a \textbf{P}retrained \textbf{O}ptimizer \textbf{T}ransfer and \textbf{A}daptation framework that exploits existing search capabilities through cooperation and uses the resulting experience to develop constrained search behavior. Constraint-aware transfer (CT) coordinates pretrained and population-guided search while keeping pretrained policies frozen. Trajectory-based policy adaptation further refines these policies through group-relative comparisons of cooperative search outcomes. Across four pretrained optimizers, CT increases the average feasibility rate from 52.7\% with rule-based constraint handling to 86.7\%. Policy adaptation yields further optimization gains beyond the original cooperative search environment, and POTA-A2M achieves the best overall average rank across the evaluated constrained benchmarks.
\end{abstract}

\section{Introduction}
Pretrained optimizers offer a new paradigm for black-box optimization, in which reusable search strategies are learned from prior optimization experience \citep{chen2022optformer,song2024position}. Recent advances have demonstrated the potential of learning transferable search strategies across diverse objective landscapes \citep{lange2023les,li2024pom,han2025epom}, as well as acquiring and refining search capabilities through trajectory imitation and optimization feedback \citep{yao2026am,han2026metadistill}. Beyond generalization across objective landscapes, a fundamental question is how learned search capabilities can be reused and extended when the requirements of effective search themselves change. Functional constraints provide a particularly revealing setting for investigating this question, as they change the criteria governing search progress even when the objective landscape remains fixed \citep{xu2023config,wang2025cei}. For existing pretrained optimizers, which are predominantly developed for unconstrained or box-constrained optimization, this shift can create a mismatch between the search capabilities acquired during pretraining and those required for constrained optimization.

In unconstrained optimization, objective improvement provides a direct criterion for guiding search. Under functional constraints, search feedback also conveys information about feasibility, and effective search requires coordinating objective improvement with feasibility exploration \citep{nguyen2024optimistic,ascia2025furbo}. The interplay between the two varies substantially across problems and search regions, posing new demands on the search strategies acquired during pretraining. Consequently, strategies that are effective for objective improvement may provide limited guidance for discovering feasible regions or navigating complex feasibility boundaries \citep{tian2024boundary}. Learning to coordinate objective improvement and feasibility exploration through pretraining would require exposure to diverse interactions between objective and constraint landscapes, introducing an additional dimension of complexity into the construction of representative training distributions \citep{wang2026instance}. Yet a pretrained optimizer may retain effective search strategies for contexts that it cannot reliably reach through independent constrained search. The utility of learned search strategies thus depends in part on the search states encountered during optimization, suggesting an opportunity to reuse capabilities that remain underutilized in independent search. This raises a fundamental question: how can existing search capabilities be exploited in constrained optimization while providing a foundation for acquiring the complementary capabilities required by functional constraints?

To address this question, we propose POTA (Pretrained Optimizer Transfer and Adaptation), a cooperative search framework that decouples the exploitation of existing search capabilities from the learning of complementary search behavior. Specifically, constraint-aware transfer (CT) coordinates pretrained and population-guided search under strict and progressively relaxed feasibility requirements, allowing the two search processes to mutually shape the search states they encounter. The resulting complementary search contexts enable pretrained strategies to contribute effectively to constrained optimization while keeping the pretrained policies frozen. Cooperative search also expands the experience available for policy learning: the resulting trajectories expose pretrained optimizers to search states and optimization feedback that may be difficult to obtain through independent search. POTA leverages these trajectories for policy adaptation, using group-relative comparisons of complete search outcomes to guide the refinement of pretrained policies. In this way, the process of exploiting existing search capabilities generates experience for their further development, allowing pretrained optimizers to acquire complementary search behavior through cooperation.

Our main contributions are as follows: (i) we investigate the transferability of learned search capabilities under functional constraints, showing empirically that pretrained strategies remain effective even when independent search struggles to find feasible solutions; (ii) we develop a constraint-aware transfer mechanism that coordinates pretrained and population-guided search across complementary feasibility requirements to exploit learned search capabilities; and (iii) we develop a trajectory-based policy adaptation mechanism that refines pretrained policies using cooperative search experience, with benefits extending beyond the original cooperative search environment. Extensive experiments across four pretrained optimizers demonstrate POTA's effectiveness in transferring and developing learned search capabilities.

\begin{figure*}[t]
\centering
\includegraphics[width=\textwidth]{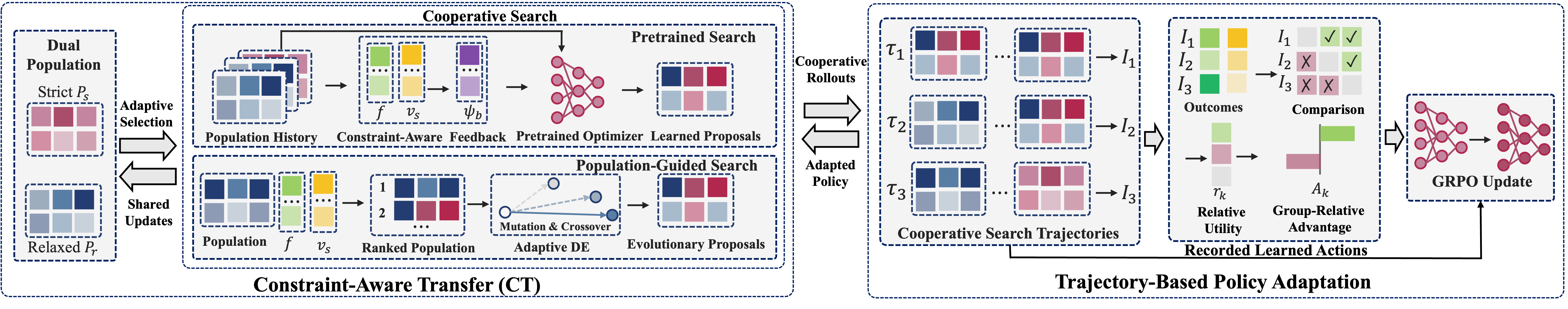}
\caption{Overview of POTA. Constraint-aware transfer (left) coordinates pretrained and population-guided search across strict and relaxed populations. At each iteration, a population and a proposal operator are adaptively selected, and the generated batch is evaluated once and shared with both populations for selection. Trajectory-based policy adaptation (right) compares terminal outcomes $I_k=(f_k,v_{\mathrm{rep},k})$ of cooperative rollouts to compute relative utilities $r_k$ and group-relative advantages $A_k$. GRPO uses these advantages and the recorded learned actions to update the policy for subsequent cooperative search.}
\label{fig:pota_framework}
\end{figure*}

\section{Related Work}

\subsection{Pretrained Optimizers}
Learning to optimize seeks to acquire search strategies that generalize across optimization problems \citep{chen2024symbol,jiang2025klec}. LES \citep{lange2023les} and LGA \citep{lange2023lga} employ meta-learning to discover evolution strategy updates and genetic operators, while EvoTF \citep{lange2024evotf} learns evolutionary search behavior from optimization trajectories. POM \citep{li2024pom} and EPOM \citep{han2025epom} develop pretrained models for zero-shot optimization across diverse objective landscapes, while A2M \citep{yao2026am} acquires and refines search strategies through trajectory imitation. Broader studies on the integration of evolutionary computation and large language models (LLMs) \citep{wu2024evolutionary} investigate the optimization capabilities of pretrained LLMs \citep{huang2025evaluation} and model reuse through evolutionary architectural reassembly \citep{wu2026building}. For learned optimizers, training problem generation \citep{wang2026instance} and auxiliary search feedback \citep{blumer2026context} offer further directions for developing search capabilities. An important question is how the acquired search capabilities can be reused when the requirements of optimization change.

\subsection{Search under Functional Constraints}
Effective constrained optimization requires coordinating objective improvement and feasibility exploration. Feasibility rules prioritize feasible solutions \citep{deb2000constraints}, while stochastic ranking and $\epsilon$-constraint handling preserve objective-driven search under constraint violations \citep{runarsson2000ranking,takahama2010epsilon}. Subsequent studies explore objective-informed selection \citep{wang2016frofi} and adaptive penalties \citep{pan2025stage,wang2023tapco,demelo2024dso}. These principles have been incorporated into differential evolution (DE) \citep{price2005de} through unified search strategies \citep{trivedi2017ude,trivedi2018iude,trivedi2024udeiii}, relaxed feasibility handling \citep{polakova2017lshade44,fan2018lshadeepsilon}, and adaptive search \citep{zamuda2017calshade,stanovov2024clsrde,tao2026rdexcsop,chauhan2026de2ls}. Other approaches exploit objective-constraint relationships \citep{wang2020corco,li2025amaotco}, search history \citep{li2023apcsh}, and adaptive evaluation allocation \citep{huang2024dasde}, alongside advances in constrained evolution strategies \citep{hellwig2018mages}. Complementary proposal generation, helper objectives, and cooperative search exploit diverse search behaviors \citep{wang2019c2ode,xu2019hecode,xu2021coccde,gao2022hyco,li2024ccef}. Recent learning-based approaches explore meta-learned search guidance and generative modeling for constrained optimization \citep{du2026metasg,om2026posterior}. These developments motivate cooperative search to address complementary search requirements. POTA investigates how such cooperation can exploit pretrained search capabilities by shaping the population states and feedback that guide learned strategies.

\subsection{Adaptation of Learned Search Strategies}
Optimization experience can inform the adaptation of search strategies at different levels \citep{wang2026abom}. LLM-based approaches investigate algorithm selection \citep{wu2025llm}, online algorithm design \citep{zhang2026online}, and the coordinated evolution of algorithmic components \citep{zhang2026semantics}. At the search policy level, A2M \citep{yao2026am} refines learned search strategies through performance-driven optimization, while MetaDistill \citep{han2026metadistill} combines knowledge distillation with self-supervised fine-tuning on unseen tasks. The development of search capabilities thus depends in part on the optimization experience available for learning. Under functional constraints, the experience acquired through independent search depends on the states that the optimizer can reach. POTA obtains adaptation experience through cooperative search, exposing pretrained policies to population states and optimization outcomes arising from complementary search behavior. 

\section{Method}
\label{sec:icml_method}
POTA exploits and develops pretrained search capabilities through cooperative search (Figure~\ref{fig:pota_framework}). Constraint-aware transfer (CT) organizes the search states and feedback encountered by pretrained policies according to complementary feasibility preferences. As pretrained proposals contribute to population evolution, they also influence the subsequent search states from which new proposals are generated. The resulting trajectories connect learned actions to complete constrained optimization outcomes, providing the experience for adapting the same policies to functional constraints.

\subsection{Problem Formulation}
We consider constrained single-objective black-box optimization over a bounded decision space $\Omega=\prod_{d=1}^{D}[l_d,u_d]$, with dimension $D$ and variable bounds $l_d<u_d$:
\begin{equation}
\begin{aligned}
\min_{\boldsymbol x\in\Omega}\quad & f(\boldsymbol x),\\
\mathrm{s.t.}\quad & g_j(\boldsymbol x)\leq 0,\quad j=1,\ldots,M,\\
& |h_k(\boldsymbol x)|\leq\delta,\quad k=1,\ldots,p,
\end{aligned}
\end{equation}
where $f$ is the objective, $g_j$ and $h_k$ are inequality and equality constraints, respectively, $M+p>0$, and $\delta\geq0$ is the equality tolerance. We quantify constraint violation during search as
\begin{equation}
v_s(\boldsymbol x)=\sum_{j=1}^{M}[g_j(\boldsymbol x)]_+ + \sum_{k=1}^{p}[|h_k(\boldsymbol x)|-\delta]_+,
\end{equation}
where $[a]_+=\max(a,0)$, and a candidate is feasible if $v_s(\boldsymbol x)=0$. Search operates in normalized coordinates $\boldsymbol y\in[0,1]^D$, with $y_d=(x_d-l_d)/(u_d-l_d)$. Each function evaluation (FE) obtains the objective and all constraint values in the original decision space.

\subsection{Constraint-Aware Transfer}
CT enables pretrained policies to exploit their acquired objective search capabilities at different levels of feasibility. Drawing on cooperative constraint handling \citep{xu2021coccde,li2024ccef}, we maintain a strict population $P_s$ and a relaxed population $P_r$, each of size $N$. Let $t$ denote the consumed FEs and $B$ the evaluation budget. Both populations are initialized from a common uniformly sampled population $P_0$ evaluated once, so $t=N$. Following feasibility rules \citep{deb2000constraints} and $\epsilon$-constraint handling \citep{takahama2010epsilon}, their thresholds are $\epsilon_s(t)=0$ and $\epsilon_r(t)=\epsilon_0[1-t/(\tau B)]_+^\nu$, where $\epsilon_0$ is the $q_0$-quantile of search violations in $P_0$, and $\tau\in(0,1]$ and $\nu>0$ control the relaxation period and decay rate. In context $b\in\{s,r\}$, candidates satisfying $v_s\leq\epsilon_b(t)$ take precedence and are compared by objective value. Other candidates are compared by violation, with objective value breaking ties. We denote this preference by $\prec_{\epsilon_b(t)}$. The strict context prioritizes feasibility throughout search, while the relaxed context allows objective-driven exploration under a gradually tightening feasibility requirement. Both contexts enforce strict feasibility priority after $t\geq\tau B$. These complementary preferences determine both the feedback observed by the pretrained policy and the population states from which it generates proposals.

\textbf{Constraint-aware feedback.} Given the two feasibility contexts, CT expresses their search preferences through the existing scalar feedback interface of pretrained policies. Using the history $\mathcal H_b$ of $H$ population frames and the current feasibility threshold, we define
\begin{equation}
\psi_b(f,v_s)=
\begin{cases}
\widehat f, & v_s\leq\epsilon_b(t),\\
C_v+C_v\log(1+e/s_v), & v_s>\epsilon_b(t),
\end{cases}
\end{equation}
where $e=[v_s-\epsilon_b(t)]_+$, $\widehat f$ is the objective centered by its historical median, scaled by its historical standard deviation with numerical safeguards, and clipped to $[-C_f,C_f]$. The scale $s_v>0$ is determined from the median of historical positive excess violations. With $C_v>C_f>0$, admissible candidates receive lower feedback than inadmissible ones. This mapping conveys objective progress within the admissible region and violation reduction outside it. Consequently, the same frozen policy can generate proposals under distinct feasibility preferences using its existing input interface. Appendix~\ref{sec:method_search} details the normalization and model-specific input adapters.

\textbf{Cooperative population evolution.} Constraint-aware feedback guides pretrained search within the population states it encounters. To extend the range of states available to the pretrained policy, CT incorporates complementary exploration informed by the current population. At each iteration, both populations are sorted under their respective preferences, with histories aligned accordingly. CT selects a donor context $b^\star\in\{s,r\}$ and a proposal operator. The pretrained policy generates proposals from the donor history and its constraint-aware feedback through a model-specific adapter with fixed parameters $\theta$. Population-guided (PG) search generates complementary proposals from the ranked donor using adaptive differential evolution \citep{price2005de}. After displacement control or boundary handling, the proposal batch $U_t=(\boldsymbol u_1,\ldots,\boldsymbol u_N)$ is evaluated once and shared across both sorted populations:
\begin{equation}
\boldsymbol y_{b,i}^{t+N}=
\begin{cases}
\boldsymbol u_i, & \boldsymbol u_i\prec_{\epsilon_b(t)}\boldsymbol y_{b,i}^{t},\\
\boldsymbol y_{b,i}^{t}, & \mathrm{otherwise},
\end{cases}
\end{equation}
for $b\in\{s,r\}$ and $i=1,\ldots,N$, where $\boldsymbol y_{b,i}^{t}$ is the corresponding indexed individual. Thresholds remain fixed within each batch, comparisons use objective and violation values in the original decision space, and both histories advance after selection. Through these shared updates, complementary exploration can bring the pretrained policy into new search regions, while useful learned proposals become part of the population history that guides subsequent search. A proposal generated under one feasibility preference can also advance the population maintained under the other. The interaction between proposal generation and population evolution thus takes place throughout the search trajectory. CT maintains the best-so-far solution $\boldsymbol x^\star$ by comparing all valid evaluated candidates lexicographically by $(v_{\mathrm{rep}},f)$, where the reporting violation $v_{\mathrm{rep}}$ is defined in Appendix~\ref{sec:method_problem}. Both violation measures identify the same feasible region.

\textbf{Context-dependent search allocation.} The usefulness of learned proposals can vary with the feasibility context and the progress of search. CT therefore adapts evaluation allocation to the donor population \citep{huang2024dasde} and proposal operator \citep{gong2011adaptive}. Donor selection uses recent best-so-far and parent-level improvements. Let $\phi_b$ be the strictly feasible fraction of the donor and $\chi=\mathbf 1_{\{\phi_b\geq\kappa\}}$ distinguish two feasibility regimes using threshold $\kappa$. Operator qualities $Q_o=Q_{b,\chi,o}$ for $o\in\{\mathrm L,\mathrm{PG}\}$ are maintained separately in each context and regime. The probability of invoking the pretrained policy is
\begin{equation}
\label{eq:pota_source_prob_main}
p_{\mathrm L}(b,\chi)=p_{\min}+(p_{\max}-p_{\min})\frac{Q_{\mathrm L}}{Q_{\mathrm L}+Q_{\mathrm{PG}}},
\end{equation}
where $p_{\min}$ and $p_{\max}$ bound the allocation to learned proposals, and PG search is invoked with probability $1-p_{\mathrm L}(b,\chi)$. The selected operator's quality is updated by an exponential moving average of the fraction of proposals that reduce positive violation or improve the objective between strictly feasible parents and proposals. Credit is measured against generating parents independently of shared selection, providing a common progress criterion across feasibility contexts. Both allocation mechanisms retain positive selection probabilities. Proposal credit also controls learned displacement scaling via an upper confidence bound strategy \citep{auer2002finite}. PG search uses complementary mutation strategies \citep{wang2019c2ode,trivedi2024udeiii} and success-history parameter adaptation \citep{zhang2009jade,tanabe2013shade}. Appendix~\ref{sec:method_search} specifies these mechanisms. CT repeats this process while $t+N\leq B$, keeping policy parameters fixed and recording learned actions during trajectory collection. As the populations evolve, the recorded actions capture the behavior of the pretrained policy across changing feasibility contexts.

\begin{table*}[!t]
\caption{Transfer across frozen pretrained optimizers.}
\label{tab:pota_transfer}\label{tab:pota_transfer_suites}
\centering
\small
\setlength{\tabcolsep}{4pt}
\begin{tabular*}{\linewidth}{@{\extracolsep{\fill}}lccccccc@{}}
\toprule
 & \multicolumn{3}{c}{FR (\%)} & \multicolumn{4}{c}{CT vs. Rank (+/-/=)} \\
\cmidrule(lr){2-4}\cmidrule(lr){5-8}
Optimizer & Original & + Rank & + CT & All CEC & CEC2006 & CEC2010 & CEC2017 \\
\midrule
A2M & 11.047 & 46.318 & \textbf{86.434} & 169/1/2 & 23/0/1 & 36/0/0 & 110/1/1 \\
POM & 10.078 & 46.705 & \textbf{86.628} & 167/3/2 & 23/0/1 & 36/0/0 & 108/3/1 \\
LES & 10.659 & 68.411 & \textbf{86.628} & 157/10/5 & 24/0/0 & 35/1/0 & 98/9/5 \\
EvoTF & 9.302 & 49.225 & \textbf{87.209} & 170/2/0 & 24/0/0 & 35/1/0 & 111/1/0 \\
Mean/Total & 10.271 & 52.665 & \textbf{86.725} & 663/16/9 & 94/0/2 & 142/2/0 & 427/14/7 \\
\bottomrule
\end{tabular*}
\end{table*}

\subsection{Trajectory-Based Policy Adaptation}
Cooperative population evolution changes the search states encountered by pretrained policies and provides experience for developing their capabilities. The progress criterion in CT allocates evaluations according to immediate proposal improvements, while shared updates allow learned actions to influence later search through the population histories they help create. POTA evaluates these actions in the context of complete cooperative search outcomes and adapts pretrained policies via group-relative policy optimization (GRPO) \citep{shao2024deepseekmath}. We represent the learned generator as a stochastic policy $\pi_\theta$ with evaluable action likelihoods. Each action comprises the sampled variables for one proposal batch, with log likelihood summed over batch coordinates. The optimization problem, PG proposals, and population transitions constitute the policy's search environment.

For each training problem, we collect $K\geq2$ complete CT rollouts under common fixed parameters $\theta_{\mathrm{old}}$ and with a shared initial population, using independent policy random streams. Let $I_k=(f_k,v_{\mathrm{rep},k})$ denote the objective and reporting violation of the terminal best-so-far solution. Feasible outcomes take precedence, with feasible pairs compared by objective value and infeasible pairs by violation. The comparison $\operatorname{cmp}(I_k,I_l)$ returns $1$, $-1$, or $0$ for a win, loss, or tie using the tolerances in Appendix~\ref{sec:method_grpo}. The group-relative utility of rollout $k$ is
\begin{equation}
r_k=\frac{1}{K-1}\sum_{l\ne k}\operatorname{cmp}(I_k,I_l).
\end{equation}
The utility compares complete cooperative search outcomes under constrained optimization preferences without requiring a common numerical scale for objectives and violations. It provides feedback on the overall search performance associated with each sequence of learned actions. We normalize the utilities within the group to obtain the trajectory advantage:
\begin{equation}
A_k=\frac{r_k-\bar r}{\max(\operatorname{Std}_K(r),\zeta_A)},
\end{equation}
where $\bar r$ and $\operatorname{Std}_K(r)$ are the group mean and population standard deviation, and $\zeta_A>0$ stabilizes normalization.

Each retained learned action $j\in\mathcal R_k$ receives the trajectory advantage $A_k$, linking the proposal behavior observed across feasibility contexts to the terminal cooperative search outcome. Action likelihoods are evaluated at recorded policy inputs and sampled actions before displacement and boundary transformations. We minimize the trajectory-averaged loss:
\begin{equation}
\mathcal L(\theta)=\frac{1}{K}\sum_{k=1}^{K}\frac{1}{|\mathcal R_k|}\sum_{j\in\mathcal R_k}L_{k,j},
\end{equation}
where
\begin{equation}
L_{k,j}=-\min(\rho_{k,j}A_k,\bar\rho_{k,j}A_k)+\lambda_{\mathrm{KL}}\widehat{\mathcal K}_{k,j}.
\end{equation}
Here $\rho_{k,j}$ is the likelihood ratio obtained by exponentiating the stabilized log-likelihood difference between the current and rollout policies, and $\bar\rho_{k,j}=\operatorname{clip}(\rho_{k,j},1-\eta,1+\eta)$ with $\eta\in(0,1)$. The local conditional KL regularizer $\widehat{\mathcal K}_{k,j}$ penalizes deviation from a reference policy $\theta_{\mathrm{ref}}$ fixed within each training stage, with weight $\lambda_{\mathrm{KL}}\geq0$. Averaging over retained actions gives equal outer weight to trajectories with different numbers of learned invocations. Updates require a nonempty replay set for every rollout and at least one nonzero trajectory advantage. Appendix~\ref{sec:method_grpo} specifies the stochastic policy interfaces, likelihood computation, action replay, and safeguards. The adapted policy retains the original proposal interface, so its updated search behavior can shape subsequent cooperative search and can also be used in independent deployment.

\section{Experiments}
Our experiments examine how pretrained search capabilities can be exploited and developed under functional constraints. We study the transfer of frozen pretrained optimizers (RQ1), the search capabilities they retain within cooperative search (RQ2), and the development of these capabilities through cooperative search experience (RQ3). We then evaluate the resulting constrained optimization performance of POTA-A2M.

\subsection{Experimental Setup}
\label{sec:pota_exp_setup}
We evaluate four pretrained optimizers: A2M \citep{yao2026am}, POM \citep{li2024pom}, LES \citep{lange2023les}, and EvoTF \citep{lange2024evotf}. All four are evaluated for transfer and adaptation, with A2M used for proposal-level analysis, controlled comparisons, and overall performance evaluation. Original denotes the initial pretrained policy, and Stage I denotes the policy adapted through cooperative search on synthetic constrained problems. Original + CT and Stage I + CT deploy these policies within CT, respectively. Stage II denotes continued adaptation. We refer to Stage I + CT with A2M as POTA-A2M. The main evaluation comprises 172 CEC instances: 24 CEC2006 functions \citep{pota_cec2006} in their native dimensions, 18 CEC2010 functions \citep{pota_cec2010} at 10D and 30D (36 instances), and 28 CEC2017 functions \citep{pota_cec2017} at 10D, 30D, 50D, and 100D (112 instances). All comparators within each campaign share FE budgets of $5\times10^5$ for CEC2006 and $20{,}000D$ for CEC2010 and CEC2017. The main constrained-optimizer comparison uses 25 independent runs per instance with common seeds across methods; most auxiliary experiments use three runs. We report feasibility rate (FR), average rank (AR), and instance-level wins, losses, and ties (+/-/=) using the criteria in Appendix~\ref{sec:performance_measures}. CT uses $N=100$, $H=5$, $\delta=10^{-4}$, and learned-call probability bounds of 0.05 and 0.35. Appendix~\ref{sec:exp_setup} details the configurations and protocols.

\begin{table*}[!t]
\caption{Proposal-level search statistics before and after adaptation.}
\label{tab:pota_fgain}
\label{tab:pota_fgain_before_after}
\centering
\small
\setlength{\tabcolsep}{3pt}
\renewcommand{\arraystretch}{1.08}
\begin{tabular*}{\linewidth}{@{\extracolsep{\fill}}lccccccccc@{}}
\toprule
\multirow{3}{*}{Benchmark} & \multirow{3}{*}{Instances} & \multicolumn{4}{c}{Stage I + CT (\%)} & \multicolumn{4}{c}{FGain ($10^{-4}$)} \\
\cmidrule(lr){3-6}\cmidrule(lr){7-10}
& & \multicolumn{2}{c}{ASR} & \multicolumn{2}{c}{Coverage} & \multicolumn{2}{c}{Original + CT} & \multicolumn{2}{c}{Stage I + CT} \\
\cmidrule(lr){3-10}
& & A2M & PG & A2M & PG & A2M & PG & A2M & PG \\
\midrule
CEC2006 & 24 & 9.542 & 13.734 & 9.718 & 21.688 & 4.942 & 3.740 & 5.208 & 3.532 \\
CEC2010 10D & 18 & 4.604 & 11.377 & 19.373 & 40.594 & 4.623 & 6.597 & 3.930 & 6.830 \\
CEC2010 30D & 18 & 4.430 & 14.654 & 14.255 & 43.134 & 7.541 & 3.930 & 8.286 & 3.807 \\
CEC2017 10D & 28 & 3.456 & 11.088 & 16.914 & 35.766 & 1.062 & 1.805 & 0.982 & 1.751 \\
CEC2017 30D & 28 & 2.922 & 13.453 & 11.303 & 39.072 & 0.487 & 1.150 & 0.485 & 0.989 \\
CEC2017 50D & 28 & 2.639 & 15.633 & 10.208 & 36.511 & 0.412 & 0.992 & 0.520 & 1.148 \\
CEC2017 100D & 28 & 2.740 & 17.466 & 8.551 & 34.148 & 0.394 & 0.775 & 0.299 & 0.791 \\
\midrule
All CEC & 172 & 3.941 & 15.652 & 11.068 & 35.153 & 2.346 & 2.392 & 2.377 & 2.368 \\
\bottomrule
\end{tabular*}
\end{table*}

\subsection{Transfer without Adaptation (RQ1)}

We first examine whether pretrained search strategies can be reused under functional constraints with fixed policy parameters. We compare the original objective-driven deployment (Original), independent learned search with feasibility-based selection (Rank), and cooperative search with CT. Table~\ref{tab:pota_transfer} shows that Rank increases the mean FR from 10.3\% to 52.7\%, with LES reaching 68.4\% and the other three remaining below 50\%. CT further raises the mean FR to 86.7\%, reduces the range across optimizers from 22.1 to 0.8 percentage points, and achieves 663 wins against 16 losses across 688 optimizer-instance combinations. The four optimizers differ considerably in their response to feasibility-based selection, yet all achieve similar feasibility rates when deployed within cooperative search. Cooperative search thus enables a consistent improvement in feasibility across distinct pretrained search strategies.

\subsection{Retained Search Value (RQ2)}
\label{sec:main_weight}

The feasibility gains in RQ1 raise a question central to the reuse of pretrained optimizers: can their acquired search strategies effectively improve feasible solutions within CT? We investigate this capability using A2M. To quantify its proposal-level objective improvement among feasible solutions, we measure normalized feasible objective gain (FGain) per evaluated proposal for operator $o$:
\begin{equation}
G_o=\frac{\sum_{(\boldsymbol x,\boldsymbol u)\in\mathcal V_o}[f(\boldsymbol x)-f(\boldsymbol u)]_+}{n_os_{f,0}}.
\end{equation}
Here $\mathcal V_o$ contains valid strictly feasible parent-child pairs, $n_o$ counts evaluated proposals excluding initialization, and $s_{f,0}$ is an objective scale from the initial population. FGain measures positive feasible objective reductions per evaluated proposal, irrespective of acceptance, and is averaged over instances. Feasible-pair coverage is the fraction of proposals forming valid strictly feasible parent-child pairs, and acceptance success rate (ASR) is the fraction accepted by at least one population. Table~\ref{tab:pota_fgain} reports FGain before and after adaptation, with ASR and coverage for Stage I + CT. Appendix~\ref{sec:proposal_attribution} details the attribution protocol.

\begin{table}[!t]
\caption{Proposal and policy-weight ablations within CT.}
\label{tab:pota_generators}
\centering
\small
\setlength{\tabcolsep}{3pt}
\begin{tabularx}{\linewidth}{@{}>{\raggedright\arraybackslash}Xr@{}}
\toprule
Comparison & +/-/= \\
\midrule
\multicolumn{2}{@{}l}{\textbf{Proposal mechanisms: All CEC}} \\
POTA-A2M vs. Single-strategy PG & 134/11/27 \\
POTA-A2M vs. Adaptive PG-only & 61/57/54 \\
Learned + PG vs. PG replacement & 71/56/45 \\
\midrule
\multicolumn{2}{@{}l}{\textbf{Weights: CEC2010}} \\
Original + CT vs. Random + CT & 16/12/8 \\
Stage I + CT vs. Random + CT & 19/9/8 \\
\bottomrule
\end{tabularx}
\end{table}

\begin{table}[!t]
\caption{POTA-A2M vs. alternative learned-search designs.}
\label{tab:pota_alternatives}
\centering
\small
\setlength{\tabcolsep}{3pt}
\renewcommand{\arraystretch}{1.08}
\begin{tabularx}{\linewidth}{@{}>{\raggedright\arraybackslash}Xr@{}}
\toprule
\textbf{Configuration} & \textbf{+/-/=} \\
\midrule
\multicolumn{2}{@{}l}{\textbf{Alternative search designs}} \\
Dual-population A2M & 164/4/4 \\
A2M with PG fusion & 164/5/3 \\
A2M with constraint encoding & 166/6/0 \\
Relaxed A2M & 167/4/1 \\
A2M with learned differences & 166/6/0 \\
\midrule
\multicolumn{2}{@{}l}{\textbf{A2M-only training/deployment}} \\
Pretrained A2M-only & 172/0/0 \\
Adapted A2M-only & 170/0/2 \\
\bottomrule
\end{tabularx}
\end{table}

Frozen A2M achieves an aggregate FGain of 2.346, comparable to 2.392 for PG proposals. A2M achieves higher FGain on CEC2006 and 30D CEC2010, reaching 7.541 against 3.930 for PG on the latter. PG achieves higher FGain on the remaining five problem groups. After adaptation, the aggregate FGain values of A2M and PG are 2.377 and 2.368, respectively, with the relative performance pattern preserved across all seven problem groups. In Stage I + CT, learned proposals achieve an ASR of 3.9\% and feasible-pair coverage of 11.1\%, compared with 15.7\% and 35.2\% for PG. Together with the feasibility gains in RQ1, these results reveal two aspects of transferring pretrained search capabilities to functional constraints: reaching search states in which acquired strategies can be effectively applied and exploiting these strategies to improve feasible solutions. Cooperative population evolution connects these aspects by incorporating the objective improvements generated by pretrained policies into subsequent constrained search. The resulting population histories also provide optimization experience for further developing the acquired search capabilities.

\begin{table}[!t]
\caption{POTA-A2M vs. population and allocation variants.}
\label{tab:pota_ablation}
\centering
\small
\setlength{\tabcolsep}{3pt}
\renewcommand{\arraystretch}{1.08}
\begin{tabularx}{\linewidth}{@{}>{\raggedright\arraybackslash}Xr@{}}
\toprule
\textbf{Configuration} & \textbf{+/-/=} \\
\midrule
\multicolumn{2}{@{}l}{\textbf{Population organization}} \\
Strict-only & 77/55/40 \\
Relaxed-only & 80/51/41 \\
No shared updates & 66/62/44 \\
Uniform donor selection & 61/56/55 \\
\midrule
\multicolumn{2}{@{}l}{\textbf{Search allocation}} \\
Fixed allocation ($p_{\mathrm L}=0.1$) & 58/58/56 \\
Fixed allocation ($p_{\mathrm L}=0.2$) & 71/46/55 \\
Fixed allocation ($p_{\mathrm L}=0.3$) & 78/40/54 \\
\bottomrule
\end{tabularx}
\end{table}

\begin{table}[!t]
\caption{Policy adaptation across four optimizers. CT and Standalone: Stage I vs. Original; Continued: Stage II vs. Stage I.}
\label{tab:pota_adaptation}
\centering
\small
\setlength{\tabcolsep}{2pt}
\begin{tabular*}{\linewidth}{@{\extracolsep{\fill}}lccc@{}}
\toprule
Optimizer & CT & Standalone & Continued \\
\midrule
A2M & 64/55/53 & 92/51/29 & 52/46/48 \\
POM & 59/58/55 & 92/50/30 & 48/44/54 \\
LES & 71/45/56 & 73/59/40 & 50/46/50 \\
EvoTF & 66/60/46 & 71/65/36 & 55/49/42 \\
\bottomrule
\end{tabular*}
\end{table}

We next examine the contribution of learned search to terminal optimization performance (Table~\ref{tab:pota_generators}). POTA-A2M achieves 134/11/27 against single-strategy PG and 61/57/54 against adaptive PG-only. Under a fixed reference invocation schedule, retaining learned proposals yields 71 wins against 56 losses over PG replacement. On CEC2010, Original + CT and Stage I + CT achieve 16/12/8 and 19/9/8 against the randomly initialized policy (Random + CT), respectively. Both the proposal replacement and weight comparisons exhibit positive win/loss balances, indicating that learned proposals and pretrained policy weights contribute to cooperative search performance in these settings. Appendices~\ref{sec:de_controls} and~\ref{sec:weight_ablation} detail the controls.

The variation in objective gains across problem groups motivates examining how cooperative search organizes the states and opportunities for learned proposals. POTA-A2M achieves more wins than losses against either feasibility context alone (Table~\ref{tab:pota_ablation}). The comparisons with no shared updates and uniform donor selection yield 66/62/44 and 61/56/55, respectively. Regarding evaluation allocation, POTA-A2M records an equal number of wins and losses against a fixed learned-call probability of 0.1, and more wins against fixed probabilities of 0.2 and 0.3. It also achieves at least 164 wins against each alternative learned-search design and at least 170 against the pretrained and adapted A2M-only configurations (Table~\ref{tab:pota_alternatives}). The results highlight the role of search organization in exploiting pretrained capabilities. The same population histories and search outcomes provide the experience used for policy adaptation.

\begin{table}[!t]
\caption{Adaptation experience across deployment settings (+/-/=).}
\label{tab:pota_cross_deployment}
\centering
\small
\setlength{\tabcolsep}{2.5pt}
\renewcommand{\arraystretch}{1.12}
\begin{tabular*}{\linewidth}{@{\extracolsep{\fill}}lcc@{}}
\toprule
\multirow{2}{*}{\textbf{Policy comparison}}
& \multicolumn{2}{c}{\textbf{Deployment}} \\
\cmidrule(lr){2-3}
& A2M-only & CT \\
\midrule
Independent vs. Original
& 74/75/23 & 53/64/55 \\
Cooperative vs. Original
& 81/65/26 & 64/55/53 \\
Cooperative vs. Independent
& 82/59/31 & 64/51/57 \\
\bottomrule
\end{tabular*}
\end{table}

\begin{table*}[!t]
\caption{Stage I vs. Original within CT. Calls: fraction of post-initialization batches generated by the adapted policy.}
\label{tab:pota_a2m_suites}
\centering
\small
\setlength{\tabcolsep}{3.5pt}
\renewcommand{\arraystretch}{1.12}
\begin{tabular*}{\linewidth}{@{\extracolsep{\fill}}lccccccccc@{}}
\toprule
\multirow{2}{*}{Benchmark} & \multirow{2}{*}{Instances} & \multicolumn{2}{c}{A2M} & \multicolumn{2}{c}{POM} & \multicolumn{2}{c}{LES} & \multicolumn{2}{c}{EvoTF} \\
\cmidrule(lr){3-10}
& & +/-/= & Calls (\%) & +/-/= & Calls (\%) & +/-/= & Calls (\%) & +/-/= & Calls (\%) \\
\midrule
CEC2006 & 24 & 6/6/12 & 18.765 & 4/7/13 & 19.259 & 4/6/14 & 18.577 & 3/7/14 & 14.332 \\
CEC2010 & 36 & 15/17/4 & 16.463 & 18/11/7 & 16.877 & 19/11/6 & 17.600 & 16/14/6 & 13.239 \\
CEC2017 & 112 & 43/32/37 & 11.744 & 37/40/35 & 11.820 & 48/28/36 & 12.690 & 47/39/26 & 8.709 \\
\midrule
All CEC & 172 & 64/55/53 & 12.890 & 59/58/55 & 13.040 & 71/45/56 & 13.754 & 66/60/46 & 9.709 \\
\bottomrule
\end{tabular*}
\end{table*}

\begin{table*}[!t]
\caption{Overall and high-dimensional performance. Lower AR is better; +/-/= compares POTA-A2M with each baseline. $\dagger$: re-implemented from papers and code.}
\label{tab:icml_ranks}\label{tab:icml_highdim}
\centering
\small
\setlength{\tabcolsep}{2pt}
\begin{tabular*}{\linewidth}{@{\extracolsep{\fill}}lrrrrrrrrrrr@{}}
\toprule
 & \multicolumn{5}{c}{Main CEC benchmarks} & \multicolumn{2}{c}{200D} & \multicolumn{2}{c}{500D} & \multicolumn{2}{c}{LSC} \\
\cmidrule(lr){2-6}\cmidrule(lr){7-8}\cmidrule(lr){9-10}\cmidrule(lr){11-12}
Algorithm & All AR & 2006 & 2010 & 2017 & +/-/= & AR & +/-/= & AR & +/-/= & AR & +/-/= \\
\midrule
$\epsilon$MAg-ES & 4.770 & 4.083 & 5.306 & 4.746 & 75/67/30 & 4.000 & 3/2/0 & 3.400 & 3/2/0 & 4.917 & 7/5/0 \\
SAPDE$^{\dagger}$ & 4.797 & 4.750 & 4.806 & 4.804 & 87/67/18 & 5.200 & 5/0/0 & 6.200 & 5/0/0 & 3.333 & 7/5/0 \\
RDEx & 5.468 & 5.458 & 5.778 & 5.371 & 99/49/24 & 7.000 & 5/0/0 & 6.400 & 5/0/0 & -- & -- \\
C2oDE & 5.529 & 3.417 & 5.306 & 6.054 & 101/43/28 & 3.800 & 5/0/0 & 3.800 & 4/1/0 & 3.250 & 7/5/0 \\
LSHADE44 & 5.794 & 3.625 & 7.444 & 5.728 & 91/55/26 & 10.400 & 5/0/0 & 8.200 & 4/1/0 & 4.833 & 9/3/0 \\
RDE26 & 5.840 & 5.625 & 6.056 & 5.817 & 111/43/18 & 5.800 & 5/0/0 & 6.400 & 5/0/0 & -- & -- \\
CL-SRDE & 6.102 & 7.083 & 6.250 & 5.844 & 110/44/18 & 7.400 & 5/0/0 & 6.600 & 5/0/0 & 4.000 & 8/4/0 \\
AMaOTCO$^{\dagger}$ & 6.169 & 4.458 & 7.194 & 6.205 & 103/46/23 & 8.000 & 5/0/0 & 8.800 & 5/0/0 & -- & -- \\
DAS-DE$^{\dagger}$ & 6.840 & 6.458 & 6.167 & 7.138 & 127/28/17 & 7.400 & 5/0/0 & 8.000 & 5/0/0 & 5.667 & 10/2/0 \\
COCC-DE & 7.660 & 9.625 & 6.639 & 7.567 & 126/31/15 & 5.600 & 5/0/0 & 6.400 & 5/0/0 & 6.833 & 10/2/0 \\
\textbf{POTA-A2M} & \textbf{4.015} & \textbf{2.958} & \textbf{4.306} & \textbf{4.147} & -- & \textbf{1.400} & -- & \textbf{1.800} & -- & \textbf{3.167} & -- \\
\bottomrule
\end{tabular*}
\end{table*}

\subsection{Learning from Cooperative Search (RQ3)}

The search behavior observed in RQ2 motivates developing pretrained capabilities through experience acquired within CT. In Stage I, we adapt each optimizer via GRPO on 16 synthetic constrained problems spanning 10D to 100D, with four cooperative rollouts per problem. The adapted policies remain fixed during CEC evaluation. All four achieve more wins than losses within CT, ranging from 59/58 for POM to 71/45 for LES (Table~\ref{tab:pota_adaptation}). Table~\ref{tab:pota_a2m_suites} shows that learned-call fractions are lower on CEC2017 than on CEC2006 for all four optimizers. On CEC2017, three of the four adapted policies achieve more wins than losses, with LES attaining 48/28/36. EvoTF achieves 47 wins against 39 losses while generating 8.7\% of the batches. Through shared population updates, adapted proposals can influence subsequent search even at relatively low invocation frequencies.

We further examine the search capabilities acquired through cooperative experience by deploying the adapted policies in objective-driven standalone search. The learned policy is the sole proposal mechanism, and search uses objective feedback without explicit constraint handling. All four Stage I policies achieve more wins than losses against Original, with A2M and POM each achieving 92 wins (Table~\ref{tab:pota_adaptation}). The adapted policies thus exhibit useful changes in search behavior when deployed without the population guidance and constraint-aware feedback used during adaptation.

To examine how the source of training experience affects the adapted policy, we train A2M through independent or cooperative search and evaluate both policies in A2M-only search with constraint handling and in CT. Independent adaptation achieves 74/75/23 against Original in A2M-only search and 53/64/55 in CT. Cooperative adaptation achieves more wins than losses against Original in both settings (Table~\ref{tab:pota_cross_deployment}). Against the independently adapted policy, the cooperative policy achieves 82 wins against 59 losses in A2M-only search and 64 wins against 51 losses within CT. Cooperative search thus provides optimization experience that improves the policy across deployment settings. The population states and outcomes encountered during transfer can therefore inform the development of search capabilities that remain useful in independent optimization. Appendices~\ref{sec:a2m_only_training} and~\ref{sec:cross_environment} detail the training protocols.

Finally, we examine whether continued adaptation through cooperative search can generalize to unseen function families. In Stage II, we continue adapting the Stage I policies on 26 CEC instances from 11 function families selected for low feasibility rates and evaluate them on the remaining 146 instances. All dimensions of the training families are excluded from evaluation. Each Stage II policy achieves more wins than losses against its Stage I counterpart (Table~\ref{tab:pota_adaptation}), showing that further cooperative search experience can improve performance on held-out function families. Appendix~\ref{sec:rq_adaptation} details both stages.

\subsection{Overall Performance}
We evaluate the overall constrained optimization performance of POTA-A2M against ten constrained optimizers: $\epsilon$MAg-ES~\citep{hellwig2018mages}, SAPDE~\citep{pan2025stage}, AMaOTCO~\citep{li2025amaotco}, C2oDE~\citep{wang2019c2ode}, COCC-DE~\citep{xu2021coccde}, DAS-DE~\citep{huang2024dasde}, LSHADE44~\citep{polakova2017lshade44}, CL-SRDE~\citep{stanovov2024clsrde}, RDEx~\citep{tao2026rdexcsop}, and RDE26. POTA-A2M achieves the best AR on each CEC suite and more wins than losses against every comparator, with an overall AR of 4.015 (Table~\ref{tab:icml_ranks}). On 3,240 common BBOB-constrained instances \citep{pota_bbobconstrained,hansen2021bbob-coco}, POTA-A2M ranks first among nine methods at all four evaluated dimensions. The CEC and BBOB evaluations demonstrate the reuse of the Stage I policy across benchmark distributions distinct from the synthetic problems used for adaptation.

We further examine performance beyond the dimensions used in Stage I. POTA-A2M ranks first among the methods on five CEC2010 functions \citep{pota_cec2010} at each of 200D and 500D and on 12 LSC functions \citep{xu2021LSC} at 900D or 1000D, with ARs of 1.400, 1.800, and 3.167, respectively. The same adapted policy thus participates effectively in constrained search across substantially larger decision spaces than those used for adaptation. Appendices~\ref{sec:compared_methods}, \ref{sec:overall_performance}, and~\ref{sec:app_bbob} detail the comparisons.

\section{Conclusion}
We presented POTA, a framework for extending pretrained optimizers to constrained black-box optimization through cooperative search. By organizing search across complementary feasibility contexts, POTA enables pretrained policies to exploit their acquired search capabilities and learn from the resulting cooperative search experience. Experiments across four pretrained optimizers demonstrate effective transfer and further gains through policy adaptation, with POTA-A2M achieving the best overall average rank on the evaluated CEC benchmarks and effective constrained search across diverse problem dimensions.

\label{sec:body_end}
\clearpage

\section*{Impact Statement}
This work explores how search capabilities acquired by pretrained optimizers can be reused and developed under new optimization requirements, opening opportunities for their broader application beyond conventional pretraining settings. POTA may facilitate the use of pretrained optimizers in scientific and engineering applications involving complex functional constraints, including engineering design and industrial process optimization. The reliability of such applications depends on how accurately the specified objectives and constraints represent practical requirements.

\section*{AI Disclosure Statement}
ChatGPT was used to assist with manuscript drafting and revision and the organization of the technical and experimental presentation. The authors take responsibility for verifying the technical content, results, citations, and final manuscript.

\bibliographystyle{icml2027}
\bibliography{reference}

\begin{thebibliography}{67}
\providecommand{\natexlab}[1]{#1}
\providecommand{\url}[1]{\texttt{#1}}
\expandafter\ifx\csname urlstyle\endcsname\relax
  \providecommand{\doi}[1]{doi: #1}\else
  \providecommand{\doi}{doi: \begingroup \urlstyle{rm}\Url}\fi

\bibitem[Ascia et~al.(2025)Ascia, Raponi, B\"ack, and Duddeck]{ascia2025furbo}
Ascia, P., Raponi, E., B\"ack, T., and Duddeck, F.
\newblock Feasibility-driven trust region bayesian optimization.
\newblock In \emph{Proceedings of the Fourth International Conference on Automated Machine Learning}, volume 293 of \emph{Proceedings of Machine Learning Research}, pp.\  2/1--28. PMLR, 2025.

\bibitem[Auer et~al.(2002)Auer, Cesa-Bianchi, and Fischer]{auer2002finite}
Auer, P., Cesa-Bianchi, N., and Fischer, P.
\newblock Finite-time analysis of the multiarmed bandit problem.
\newblock \emph{Machine learning}, 47\penalty0 (2):\penalty0 235--256, 2002.

\bibitem[Blumer et~al.(2026)Blumer, Martinelli, and Kaski]{blumer2026context}
Blumer, N.~S., Martinelli, J., and Kaski, S.
\newblock In-context black-box optimization with unreliable feedback.
\newblock \emph{arXiv preprint arXiv:2605.06187}, 2026.

\bibitem[Chauhan \& Trivedi(2026)Chauhan and Trivedi]{chauhan2026de2ls}
Chauhan, D. and Trivedi, A.
\newblock De-2ls: Differential evolution with lightweight late local search for constrained numerical optimization.
\newblock \emph{arXiv preprint arXiv:2606.27764}, 2026.

\bibitem[Chen et~al.(2024)Chen, Ma, Guo, Ma, Zhang, and Gong]{chen2024symbol}
Chen, J., Ma, Z., Guo, H., Ma, Y., Zhang, J., and Gong, Y.-J.
\newblock Symbol: Generating flexible black-box optimizers through symbolic equation learning.
\newblock In \emph{International Conference on Learning Representations}, volume 2024, pp.\  41907--41926, 2024.

\bibitem[Chen et~al.(2022)Chen, Song, Lee, Wang, Zhang, Dohan, Kawakami, Kochanski, Doucet, Ranzato, et~al.]{chen2022optformer}
Chen, Y., Song, X., Lee, C., Wang, Z., Zhang, R., Dohan, D., Kawakami, K., Kochanski, G., Doucet, A., Ranzato, M., et~al.
\newblock Towards learning universal hyperparameter optimizers with transformers.
\newblock \emph{Advances in Neural Information Processing Systems}, 35:\penalty0 32053--32068, 2022.

\bibitem[De~Melo et~al.(2024)De~Melo, Nascimento, and Iacca]{demelo2024dso}
De~Melo, V.~V., Nascimento, A.~M., and Iacca, G.
\newblock A co-evolutionary algorithm with adaptive penalty function for constrained optimization: Vv de melo et al.
\newblock \emph{Soft Computing}, 28\penalty0 (19):\penalty0 11343--11376, 2024.

\bibitem[Deb(2000)]{deb2000constraints}
Deb, K.
\newblock An efficient constraint handling method for genetic algorithms.
\newblock \emph{Computer methods in applied mechanics and engineering}, 186\penalty0 (2-4):\penalty0 311--338, 2000.

\bibitem[Du et~al.(2026)Du, Yu, Jiang, Tang, Xie, Liu, Hu, and Chang]{du2026metasg}
Du, Y., Yu, H., Jiang, J., Tang, S., Xie, X., Liu, H., Hu, C., and Chang, S.
\newblock Meta-black-box optimization can do search guidance for expensive constrained multi-objective optimization.
\newblock In \emph{Forty-third International Conference on Machine Learning}, 2026.

\bibitem[Dufoss{\'e} et~al.(2022)Dufoss{\'e}, Atamna, Sampaio, Brockhoff, Hansen, and Auger]{pota_bbobconstrained}
Dufoss{\'e}, P., Atamna, A., Sampaio, P.~R., Brockhoff, D., Hansen, N., and Auger, A.
\newblock Building scalable test problems for benchmarking constrained optimizers.(2022).
\newblock 2022.

\bibitem[Fan et~al.(2018)Fan, Fang, Li, Yuan, Wang, and Bian]{fan2018lshadeepsilon}
Fan, Z., Fang, Y., Li, W., Yuan, Y., Wang, Z., and Bian, X.
\newblock Lshade44 with an improved $epsilon$ constraint-handling method for solving constrained single-objective optimization problems.
\newblock In \emph{2018 IEEE congress on evolutionary computation (CEC)}, pp.\  1--8. IEEE, 2018.

\bibitem[Gao et~al.(2022)Gao, Yuan, Li, and Gao]{gao2022hyco}
Gao, X., Yuan, Y., Li, J., and Gao, W.
\newblock A hybrid search model for constrained optimization.
\newblock \emph{Discrete Dynamics in Nature and Society}, 2022\penalty0 (1):\penalty0 1190174, 2022.

\bibitem[Gong et~al.(2011)Gong, Fialho, Cai, and Li]{gong2011adaptive}
Gong, W., Fialho, A., Cai, Z., and Li, H.
\newblock Adaptive strategy selection in differential evolution for numerical optimization: an empirical study.
\newblock \emph{Information Sciences}, 181\penalty0 (24):\penalty0 5364--5386, 2011.

\bibitem[Han et~al.(2025)Han, Li, Wu, Zhang, and Wang]{han2025epom}
Han, M., Li, X., Wu, K., Zhang, X., and Wang, H.
\newblock Enhancing zero-shot black-box optimization via pretrained models with efficient population modeling, interaction, and stable gradient approximation.
\newblock In \emph{Advances in Neural Information Processing Systems}, volume 38, Main Conference, pp.\  33238--33274, 2025.
\newblock \doi{10.52202/085713-1117}.

\bibitem[Han et~al.(2026)Han, Xing, Wu, Zhang, Wang, and Wang]{han2026metadistill}
Han, M., Xing, R., Wu, K., Zhang, X., Wang, H., and Wang, Z.
\newblock Metadistill: Unlocking the performance ceiling for pretrained optimizers.
\newblock In \emph{Forty-third International Conference on Machine Learning}, 2026.

\bibitem[Hansen et~al.(2021)Hansen, Auger, Ros, Mersmann, Tu{\v{s}}ar, and Brockhoff]{hansen2021bbob-coco}
Hansen, N., Auger, A., Ros, R., Mersmann, O., Tu{\v{s}}ar, T., and Brockhoff, D.
\newblock Coco: A platform for comparing continuous optimizers in a black-box setting.
\newblock \emph{Optimization Methods and Software}, 36\penalty0 (1):\penalty0 114--144, 2021.

\bibitem[Hellwig \& Beyer(2018)Hellwig and Beyer]{hellwig2018mages}
Hellwig, M. and Beyer, H.-G.
\newblock A matrix adaptation evolution strategy for constrained real-parameter optimization.
\newblock In \emph{2018 IEEE congress on evolutionary computation (CEC)}, pp.\  1--8. IEEE, 2018.

\bibitem[Huang et~al.(2025)Huang, Wu, Zhou, Wu, Feng, Cheng, and Tan]{huang2025evaluation}
Huang, B., Wu, X., Zhou, Y., Wu, J., Feng, L., Cheng, R., and Tan, K.~C.
\newblock Evaluation of large language models as solution generators in complex optimization.
\newblock \emph{IEEE Computational Intelligence Magazine}, 20\penalty0 (4):\penalty0 56--70, 2025.

\bibitem[Huang et~al.(2024)Huang, Xu, Xiang, and Hao]{huang2024dasde}
Huang, H., Xu, Y., Xiang, Y., and Hao, Z.
\newblock Correlation-based dynamic allocation scheme of fitness evaluations for constrained evolutionary optimization.
\newblock \emph{IEEE Transactions on Evolutionary Computation}, 28\penalty0 (5):\penalty0 1250--1264, 2024.

\bibitem[Jiang et~al.(2023)Jiang, Zhan, Tan, and Zhang]{jiang2025klec}
Jiang, Y., Zhan, Z.-H., Tan, K.~C., and Zhang, J.
\newblock Knowledge learning for evolutionary computation.
\newblock \emph{IEEE transactions on evolutionary computation}, 29\penalty0 (1):\penalty0 16--30, 2023.

\bibitem[Lange et~al.(2023{\natexlab{a}})Lange, Schaul, Chen, Lu, Zahavy, Dalibard, and Flennerhag]{lange2023lga}
Lange, R., Schaul, T., Chen, Y., Lu, C., Zahavy, T., Dalibard, V., and Flennerhag, S.
\newblock Discovering attention-based genetic algorithms via meta-black-box optimization.
\newblock In \emph{Proceedings of the genetic and evolutionary computation conference}, pp.\  929--937, 2023{\natexlab{a}}.

\bibitem[Lange et~al.(2024)Lange, Tian, and Tang]{lange2024evotf}
Lange, R., Tian, Y., and Tang, Y.
\newblock Evolution transformer: In-context evolutionary optimization.
\newblock In \emph{Proceedings of the Genetic and Evolutionary Computation Conference Companion}, pp.\  575--578, 2024.

\bibitem[Lange(2023)]{lange2022evosax}
Lange, R.~T.
\newblock evosax: Jax-based evolution strategies.
\newblock In \emph{Proceedings of the Companion Conference on Genetic and Evolutionary Computation}, pp.\  659--662, 2023.

\bibitem[Lange et~al.(2023{\natexlab{b}})Lange, Schaul, Chen, Zahavy, Dalibard, Lu, Singh, and Flennerhag]{lange2023les}
Lange, R.~T., Schaul, T., Chen, Y., Zahavy, T., Dalibard, V., Lu, C., Singh, S., and Flennerhag, S.
\newblock Discovering evolution strategies via meta-black-box optimization.
\newblock In \emph{The Eleventh International Conference on Learning Representations}, 2023{\natexlab{b}}.

\bibitem[Li et~al.(2025)Li, Wang, Gao, Cui, and Zhang]{li2025amaotco}
Li, G., Wang, Z., Gao, W., Cui, L., and Zhang, Q.
\newblock Adaptive multi/many-objective transformation for constrained optimization.
\newblock \emph{IEEE Transactions on Systems, Man, and Cybernetics: Systems}, 55\penalty0 (1):\penalty0 721--734, 2025.

\bibitem[Li et~al.(2023)Li, Li, Wang, and Cui]{li2023apcsh}
Li, J., Li, G., Wang, Z., and Cui, L.
\newblock Differential evolution with an adaptive penalty coefficient mechanism and a search history exploitation mechanism.
\newblock \emph{Expert Systems with Applications}, 230:\penalty0 120530, 2023.

\bibitem[Li et~al.(2024{\natexlab{a}})Li, Wu, Li, Zhang, Wang, and Liu]{li2024pom}
Li, X., Wu, K., Li, Y.~B., Zhang, X., Wang, H., and Liu, J.
\newblock Pretrained optimization model for zero-shot black box optimization.
\newblock \emph{Advances in Neural Information Processing Systems}, 37:\penalty0 14283--14324, 2024{\natexlab{a}}.

\bibitem[Li et~al.(2024{\natexlab{b}})Li, Gong, Hu, and Li]{li2024ccef}
Li, Y., Gong, W., Hu, Z., and Li, S.
\newblock A competitive and cooperative evolutionary framework for ensemble of constraint handling techniques.
\newblock \emph{IEEE Transactions on Systems, Man, and Cybernetics: Systems}, 54\penalty0 (4):\penalty0 2440--2451, 2024{\natexlab{b}}.

\bibitem[Liang et~al.(2006)Liang, Runarsson, Mezura-Montes, Clerc, Suganthan, Coello, and Deb]{pota_cec2006}
Liang, J.~J., Runarsson, T.~P., Mezura-Montes, E., Clerc, M., Suganthan, P.~N., Coello, C.~C., and Deb, K.
\newblock Problem definitions and evaluation criteria for the cec 2006 special session on constrained real-parameter optimization.
\newblock \emph{Journal of Applied Mechanics}, 41\penalty0 (8):\penalty0 8--31, 2006.

\bibitem[Mallipeddi \& Suganthan(2010)Mallipeddi and Suganthan]{pota_cec2010}
Mallipeddi, R. and Suganthan, P.~N.
\newblock Problem definitions and evaluation criteria for the cec 2010 competition on constrained real-parameter optimization.
\newblock \emph{Nanyang Technological University, Singapore}, 24:\penalty0 910, 2010.

\bibitem[Nguyen et~al.(2024)Nguyen, Chew, Song, Low, and Jaillet]{nguyen2024optimistic}
Nguyen, Q.~P., Chew, W. T.~R., Song, L., Low, B. K.~H., and Jaillet, P.
\newblock Optimistic bayesian optimization with unknown constraints.
\newblock In \emph{International Conference on Learning Representations}, volume 2024, pp.\  2797--2808, 2024.

\bibitem[Om et~al.(2026)Om, Sim, Yun, Kang, and Park]{om2026posterior}
Om, K., Sim, K., Yun, T., Kang, H., and Park, J.
\newblock Posterior inference in latent space for scalable constrained black-box optimization.
\newblock In \emph{The Fortieth Annual Conference on Neural Information Processing Systems}, 2026.

\bibitem[Pan et~al.(2025)Pan, Si, and Wang]{pan2025stage}
Pan, Q., Si, C., and Wang, L.
\newblock A stage-based adaptive penalty method for constrained evolutionary optimization.
\newblock \emph{Expert Systems with Applications}, 269:\penalty0 126351, 2025.

\bibitem[Pol{\'a}kov{\'a}(2017)]{polakova2017lshade44}
Pol{\'a}kov{\'a}, R.
\newblock L-shade with competing strategies applied to constrained optimization.
\newblock In \emph{2017 IEEE congress on evolutionary computation (CEC)}, pp.\  1683--1689. IEEE, 2017.

\bibitem[Price et~al.(2005)Price, Storn, and Lampinen]{price2005de}
Price, K.~V., Storn, R.~M., and Lampinen, J.~A.
\newblock \emph{Differential evolution: a practical approach to global optimization}.
\newblock Springer, 2005.

\bibitem[Runarsson \& Yao(2000)Runarsson and Yao]{runarsson2000ranking}
Runarsson, T.~P. and Yao, X.
\newblock Stochastic ranking for constrained evolutionary optimization.
\newblock \emph{IEEE Transactions on evolutionary computation}, 4\penalty0 (3):\penalty0 284--294, 2000.

\bibitem[Shao et~al.(2024)Shao, Wang, Zhu, Xu, Song, Bi, Zhang, Zhang, Li, Wu, et~al.]{shao2024deepseekmath}
Shao, Z., Wang, P., Zhu, Q., Xu, R., Song, J., Bi, X., Zhang, H., Zhang, M., Li, Y., Wu, Y., et~al.
\newblock Deepseekmath: Pushing the limits of mathematical reasoning in open language models.
\newblock \emph{arXiv preprint arXiv:2402.03300}, 2024.

\bibitem[Song et~al.(2024)Song, Tian, Lange, Lee, Tang, and Chen]{song2024position}
Song, X., Tian, Y., Lange, R.~T., Lee, C., Tang, Y., and Chen, Y.
\newblock Position: Leverage foundational models for black-box optimization.
\newblock In \emph{Proceedings of the 41st International Conference on Machine Learning}, volume 235 of \emph{Proceedings of Machine Learning Research}, pp.\  46168--46180. PMLR, 2024.

\bibitem[Stanovov \& Semenkin(2024)Stanovov and Semenkin]{stanovov2024clsrde}
Stanovov, V. and Semenkin, E.
\newblock Differential evolution with success rate-based adaptation cl-srde for constrained optimization.
\newblock In \emph{2024 IEEE Congress on Evolutionary Computation (CEC)}, pp.\  1--8. IEEE, 2024.

\bibitem[Takahama \& Sakai(2010)Takahama and Sakai]{takahama2010epsilon}
Takahama, T. and Sakai, S.
\newblock Constrained optimization by the $\varepsilon$ constrained differential evolution with an archive and gradient-based mutation.
\newblock In \emph{IEEE congress on evolutionary computation}, pp.\  1--9. IEEE, 2010.

\bibitem[Tanabe \& Fukunaga(2013)Tanabe and Fukunaga]{tanabe2013shade}
Tanabe, R. and Fukunaga, A.
\newblock Success-history based parameter adaptation for differential evolution.
\newblock In \emph{2013 IEEE congress on evolutionary computation}, pp.\  71--78. IEEE, 2013.

\bibitem[Tao et~al.(2026)Tao, Yang, Zhao, Wang, Liu, and Gao]{tao2026rdexcsop}
Tao, S., Yang, Y., Zhao, R., Wang, K., Liu, S., and Gao, S.
\newblock Rdex-csop: Feasibility-aware reconstructed differential evolution with adaptive epsilon-constraint ranking.
\newblock \emph{arXiv preprint arXiv:2603.27090}, 2026.

\bibitem[Tian et~al.(2024)Tian, Zuniga, Zhang, D{\"u}rholt, Das, Chen, Matusik, and Konakovi{\'c}-Lukovi{\'c}]{tian2024boundary}
Tian, Y.-S., Zuniga, A., Zhang, X., D{\"u}rholt, J.~P., Das, P., Chen, J., Matusik, W., and Konakovi{\'c}-Lukovi{\'c}, M.
\newblock Boundary exploration for bayesian optimization with unknown physical constraints.
\newblock In \emph{Proceedings of the 41st International Conference on Machine Learning}, volume 235 of \emph{Proceedings of Machine Learning Research}, pp.\  48295--48320. PMLR, 2024.

\bibitem[Trivedi \& Chauhan(2024)Trivedi and Chauhan]{trivedi2024udeiii}
Trivedi, A. and Chauhan, D.
\newblock Ude-iii: An enhanced unified differential evolution algorithm for constrained optimization problems.
\newblock \emph{arXiv preprint arXiv:2410.03992}, 2024.

\bibitem[Trivedi et~al.(2017)Trivedi, Sanyal, Verma, and Srinivasan]{trivedi2017ude}
Trivedi, A., Sanyal, K., Verma, P., and Srinivasan, D.
\newblock A unified differential evolution algorithm for constrained optimization problems.
\newblock In \emph{2017 IEEE congress on evolutionary computation (CEC)}, pp.\  1231--1238. IEEE, 2017.

\bibitem[Trivedi et~al.(2018)Trivedi, Srinivasan, and Biswas]{trivedi2018iude}
Trivedi, A., Srinivasan, D., and Biswas, N.
\newblock An improved unified differential evolution algorithm for constrained optimization problems.
\newblock In \emph{Proceedings of 2018 IEEE Congress on Evolutionary Computation (CEC)}, pp.\  749--756. IEEE, 2018.

\bibitem[Wang et~al.(2019{\natexlab{a}})Wang, Li, Li, and Wang]{wang2019c2ode}
Wang, B.-C., Li, H.-X., Li, J.-P., and Wang, Y.
\newblock Composite differential evolution for constrained evolutionary optimization.
\newblock \emph{IEEE Transactions on Systems, Man, and Cybernetics: Systems}, 49\penalty0 (7):\penalty0 1482--1495, 2019{\natexlab{a}}.

\bibitem[Wang et~al.(2021)Wang, Li, Zhang, and Wang]{pota_decode2021}
Wang, B.-C., Li, H.-X., Zhang, Q., and Wang, Y.
\newblock Decomposition-based multiobjective optimization for constrained evolutionary optimization.
\newblock \emph{IEEE Transactions on Systems, Man, and Cybernetics: Systems}, 51\penalty0 (1):\penalty0 574--587, 2021.

\bibitem[Wang et~al.(2023)Wang, Guo, Huang, and Meng]{wang2023tapco}
Wang, B.-C., Guo, J.-J., Huang, P.-Q., and Meng, X.-B.
\newblock A two-stage adaptive penalty method based on co-evolution for constrained evolutionary optimization.
\newblock \emph{Complex \& Intelligent Systems}, 9\penalty0 (4):\penalty0 4615--4627, 2023.

\bibitem[Wang et~al.(2026{\natexlab{a}})Wang, Gong, Cao, and Ma]{wang2026instance}
Wang, C., Gong, Y.-J., Cao, Z., and Ma, Z.
\newblock Instance generation for meta-black-box optimization through latent space reverse engineering.
\newblock In \emph{Proceedings of the AAAI Conference on Artificial Intelligence}, volume~40, pp.\  37178--37186, 2026{\natexlab{a}}.

\bibitem[Wang et~al.(2026{\natexlab{b}})Wang, Jiao, Li, Zhao, Wang, Liu, and Yang]{wang2026abom}
Wang, C., Jiao, L., Li, L., Zhao, J., Wang, G., Liu, F., and Yang, S.
\newblock Task-free adaptive meta black-box optimization.
\newblock In \emph{International Conference on Learning Representations}, volume 2026, pp.\  85355--85385, 2026{\natexlab{b}}.

\bibitem[Wang et~al.(2026{\natexlab{c}})Wang, Wang, Dai, Chiang, Ng, and Petra]{wang2025cei}
Wang, H., Wang, J., Dai, Z., Chiang, N.-Y., Ng, S.~H., and Petra, C.
\newblock Convergence rates of constrained expected improvement.
\newblock \emph{Advances in Neural Information Processing Systems}, 38:\penalty0 123522--123552, 2026{\natexlab{c}}.

\bibitem[Wang et~al.(2015)Wang, Wang, Li, and Yen]{wang2016frofi}
Wang, Y., Wang, B.-C., Li, H.-X., and Yen, G.~G.
\newblock Incorporating objective function information into the feasibility rule for constrained evolutionary optimization.
\newblock \emph{IEEE Transactions on Cybernetics}, 46\penalty0 (12):\penalty0 2938--2952, 2015.

\bibitem[Wang et~al.(2019{\natexlab{b}})Wang, Li, Xue, and Wang]{wang2020corco}
Wang, Y., Li, J.-P., Xue, X., and Wang, B.-C.
\newblock Utilizing the correlation between constraints and objective function for constrained evolutionary optimization.
\newblock \emph{IEEE Transactions on Evolutionary Computation}, 24\penalty0 (1):\penalty0 29--43, 2019{\natexlab{b}}.

\bibitem[Wu et~al.(2017)Wu, Mallipeddi, and Suganthan]{pota_cec2017}
Wu, G., Mallipeddi, R., and Suganthan, P.~N.
\newblock Problem definitions and evaluation criteria for the cec 2017 competition on constrained real-parameter optimization.
\newblock \emph{National University of Defense Technology, Changsha, Hunan, PR China and Kyungpook National University, Daegu, South Korea and Nanyang Technological University, Singapore, Technical Report}, 9\penalty0 (10):\penalty0 2017, 2017.

\bibitem[Wu et~al.(2024)Wu, Wu, Wu, Feng, and Tan]{wu2024evolutionary}
Wu, X., Wu, S.-h., Wu, J., Feng, L., and Tan, K.~C.
\newblock Evolutionary computation in the era of large language model: Survey and roadmap.
\newblock \emph{IEEE Transactions on Evolutionary Computation}, 29\penalty0 (2):\penalty0 534--554, 2024.

\bibitem[Wu et~al.(2025)Wu, Feng, and Wu]{wu2025llm}
Wu, X., Feng, Y., and Wu, J.
\newblock Llm-driven evolutionary algorithm selection: bidirectional framework and sampling paradigm.
\newblock In \emph{2025 International Conference on Machine Intelligence and Nature-Inspired Computing (MIND)}, pp.\  1--7. IEEE, 2025.

\bibitem[Wu et~al.(2026)Wu, Zhou, and Tan]{wu2026building}
Wu, X., Zhou, Y., and Tan, K.~C.
\newblock Building llms like lego: Two-dimensional architecture reassembly of large language models.
\newblock In \emph{Proceedings of the 64th Annual Meeting of the Association for Computational Linguistics (Volume 1: Long Papers)}, pp.\  44939--44956, 2026.

\bibitem[Xu et~al.(2021{\natexlab{a}})Xu, Luo, Lin, Zhang, Qiao, and Wang]{xu2021LSC}
Xu, P., Luo, W., Lin, X., Zhang, J., Qiao, Y., and Wang, X.
\newblock Constraint-objective cooperative coevolution for large-scale constrained optimization.
\newblock \emph{ACM Transactions on Evolutionary Learning and Optimization}, 1\penalty0 (3):\penalty0 1--26, 2021{\natexlab{a}}.

\bibitem[Xu et~al.(2021{\natexlab{b}})Xu, Luo, Lin, Zhang, Qiao, and Wang]{xu2021coccde}
Xu, P., Luo, W., Lin, X., Zhang, J., Qiao, Y., and Wang, X.
\newblock Constraint-objective cooperative coevolution for large-scale constrained optimization.
\newblock \emph{ACM Transactions on Evolutionary Learning and Optimization}, 1\penalty0 (3):\penalty0 1--26, 2021{\natexlab{b}}.

\bibitem[Xu et~al.(2019)Xu, He, and Shang]{xu2019hecode}
Xu, T., He, J., and Shang, C.
\newblock Helper and equivalent objective different evolution for constrained optimisation.
\newblock In \emph{Proceedings of the genetic and evolutionary computation conference companion}, pp.\  9--10, 2019.

\bibitem[Xu et~al.(2023)Xu, Jiang, Svetozarevic, and Jones]{xu2023config}
Xu, W., Jiang, Y., Svetozarevic, B., and Jones, C.
\newblock Constrained efficient global optimization of expensive black-box functions.
\newblock In \emph{International Conference on Machine Learning}, pp.\  38485--38498. PMLR, 2023.

\bibitem[Yao et~al.(2026)Yao, Zhang, Li, Wu, and Tan]{yao2026am}
Yao, J., Zhang, Z., Li, Y., Wu, X., and Tan, K.~C.
\newblock Algorithm modelization: Transforming optimization algorithms into evolvable intelligence.
\newblock \emph{IEEE Computational Intelligence Magazine}, 2026.

\bibitem[Zamuda(2017)]{zamuda2017calshade}
Zamuda, A.
\newblock Adaptive constraint handling and success history differential evolution for cec 2017 constrained real-parameter optimization.
\newblock In \emph{2017 IEEE congress on evolutionary computation (CEC)}, pp.\  2443--2450. IEEE, 2017.

\bibitem[Zhang \& Sanderson(2009)Zhang and Sanderson]{zhang2009jade}
Zhang, J. and Sanderson, A.~C.
\newblock Jade: adaptive differential evolution with optional external archive.
\newblock \emph{IEEE Transactions on evolutionary computation}, 13\penalty0 (5):\penalty0 945--958, 2009.

\bibitem[Zhang et~al.(2026{\natexlab{a}})Zhang, Li, Wu, Feng, and Tan]{zhang2026online}
Zhang, Z., Li, Y., Wu, X., Feng, L., and Tan, K.~C.
\newblock Online automated algorithm design with large language models.
\newblock \emph{arXiv preprint arXiv:2609.25325}, 2026{\natexlab{a}}.

\bibitem[Zhang et~al.(2026{\natexlab{b}})Zhang, Wu, Wu, and Tan]{zhang2026semantics}
Zhang, Z., Wu, S., Wu, X., and Tan, K.~C.
\newblock Semantics-aware bilevel co-evolution: Towards automated multicomponent algorithm design.
\newblock \emph{arXiv preprint arXiv:2606.29953}, 2026{\natexlab{b}}.

\end{thebibliography}
\clearpage
\appendix
\onecolumn
\section{Detailed Methodology and Algorithms}
\label{sec:method}

This appendix details how POTA exploits pretrained search capabilities through constraint-aware transfer (CT) and develops them through cooperative search experience. We first specify the feasibility contexts, policy feedback and shared population evolution, then derive the trajectory-based policy adaptation objective. Table~\ref{tab:pota_notation} introduces the search notation; the adaptation notation is summarized in Table~\ref{tab:pota_adaptation_notation}.

\begin{table}[!ht]
\centering
\caption{Notation for constraint-aware transfer.}
\label{tab:pota_notation}
\small
\begin{tabularx}{\linewidth}{@{}lX@{}}
\toprule
Symbol & Description \\
\midrule
\multicolumn{2}{@{}l}{\textbf{Optimization problem}} \\
$D,M,p$ & Decision dimension and numbers of inequality and equality constraints \\
$\boldsymbol x,\boldsymbol y,\boldsymbol z$ & Original, unit-box and model coordinates \\
$f,g_j,h_k,\delta$ & Objective, inequality and equality constraints, and equality tolerance \\
$v_s,v_{\mathrm{rep}}$ & Search and reporting violations \\
\midrule
\multicolumn{2}{@{}l}{\textbf{Cooperative search}} \\
$N,B,t$ & Population size, FE budget and consumed FEs \\
$P_s,P_r,b^\star$ & Strict population, relaxed population and donor context \\
$\epsilon_b(t),\prec_{\epsilon_b(t)}$ & Admissibility threshold and candidate preference \\
$\mathcal H_b,H,\psi_b$ & Population history, history length and constraint-aware feedback \\
$U_t,\boldsymbol x^\star$ & Evaluated proposal batch and best-so-far solution \\
$\phi_b,\chi$ & Strictly feasible fraction and feasibility regime \\
$Q_{b,\chi,o},p_{\mathrm L}(b,\chi)$ & Operator quality and learned-call probability \\
$\alpha,F_i,CR_i$ & Learned displacement scale, PG mutation factor and crossover rate \\
\bottomrule
\end{tabularx}
\end{table}

\subsection{Problem Formulation}
\label{sec:method_problem}

We consider constrained single-objective black-box optimization over a bounded decision space, with decision vector $\boldsymbol x\in\Omega\subseteq\mathbb R^D$, $M$ inequality constraints and $p$ equality constraints ($M+p>0$):
\begin{equation}
\label{eq:pota_problem}
\begin{aligned}
\min_{\boldsymbol x\in\Omega}&\ f(\boldsymbol x),\\
\mathrm{s.t.}\quad &g_j(\boldsymbol x)\leq0,\quad j=1,\ldots,M,\\
&|h_k(\boldsymbol x)|\leq\delta,\quad k=1,\ldots,p.
\end{aligned}
\end{equation}
Here $\Omega=\prod_{d=1}^{D}[l_d,u_d]$, with $l_d<u_d$ for every coordinate $d$. The functions $f$, $g_j$, and $h_k$ denote the objective, inequality constraints, and equality constraints, respectively, and $\delta$ is the equality tolerance. The bound vectors $\boldsymbol l$ and $\boldsymbol u^{\mathrm{bd}}$ have coordinates $l_d$ and $u_d$, respectively. Search is performed in unit-box coordinates $\boldsymbol y=(\boldsymbol x-\boldsymbol l)\oslash(\boldsymbol u^{\mathrm{bd}}-\boldsymbol l)$, with model inputs expressed as $\boldsymbol z=2\boldsymbol y-1$. Here $\oslash$ and $\odot$ denote elementwise division and multiplication; evaluations use $\boldsymbol x=\boldsymbol l+(\boldsymbol u^{\mathrm{bd}}-\boldsymbol l)\odot\boldsymbol y$.

We define the search violation $v_s$ and reporting violation $v_{\mathrm{rep}}$, with $[a]_+=\max(a,0)$:
\begin{align}
v_s(\boldsymbol x)&=G(\boldsymbol x)+\sum_k[|h_k(\boldsymbol x)|-\delta]_+,\label{eq:pota_violation}\\[2pt]
v_{\mathrm{rep}}(\boldsymbol x)&=\frac{G(\boldsymbol x)+H_{\mathrm{rep}}(\boldsymbol x)}{M+p}.
\label{eq:pota_report_cv}
\end{align}
Here $G(\boldsymbol x)=\sum_j[g_j(\boldsymbol x)]_+$ and $H_{\mathrm{rep}}(\boldsymbol x)=\sum_k |h_k(\boldsymbol x)|\mathbf1_{\{|h_k(\boldsymbol x)|>\delta\}}$. Both measures identify the same feasible region, although they can induce different preferences among infeasible candidates. One function evaluation (FE) obtains the objective and all constraint values of a candidate.

\subsection{Constraint-Aware Transfer (CT)}
\label{sec:method_search}

CT organizes cooperative search around the search capabilities acquired by pretrained optimizers. Strict and relaxed feasibility contexts determine the population states and constraint-aware feedback available to the pretrained policy. Shared updates connect pretrained search with population-guided (PG) search, while adaptive allocation coordinates their use throughout the FE budget. Policy parameters remain fixed within each CT run (Figure~\ref{fig:pota_framework}).

\subsubsection{Complementary Feasibility Contexts}

To preserve opportunities for objective improvement during feasibility exploration, CT builds on cooperative objective and constraint optimization \citep{xu2021coccde} and complementary constraint handling \citep{li2024ccef} and maintains a strict population $P_s$ and a relaxed population $P_r$, each containing $N$ individuals. Let $t$ denote the number of consumed FEs and $B$ the evaluation budget. Both populations are initialized from a common population $P_0$ sampled uniformly from the unit box and evaluated once ($t=N$, $B\geq N$). Following feasibility rules \citep{deb2000constraints} and the $\epsilon$-constraint method \citep{takahama2010epsilon}, the two populations use different admissibility thresholds:
\begin{equation}
\label{eq:pota_epsilon}
\begin{aligned}
\epsilon_s(t)&=0,\\
\epsilon_r(t)&=\epsilon_0\left[1-\frac{t}{\tau B}\right]_+^{\nu}.
\end{aligned}
\end{equation}
The reference threshold $\epsilon_0$ is the empirical $q_0$-quantile ($q_0\in[0,1]$) of search violations in $P_0$, while $\tau\in(0,1]$ and $\nu>0$ control its decay. The strict population prioritizes feasibility, while the relaxed population preserves opportunities for objective improvement within a progressively restricted admissible region. Both thresholds are zero for $t\geq\tau B$, while the populations continue to maintain separate search states and statistics.

For each population $b\in\{s,r\}$, candidate preference follows the lexicographic key $(\widetilde v_b(\boldsymbol x,t),f(\boldsymbol x))$, where
\begin{equation}
\label{eq:pota_order}
\widetilde v_b(\boldsymbol x,t)=v_s(\boldsymbol x)\,\mathbf1_{\{v_s(\boldsymbol x)>\epsilon_b(t)\}}.
\end{equation}
We denote strict preference under this key by $\prec_{\epsilon_b(t)}$, with $\prec_0$ corresponding to strict feasibility priority. Each population maintains its own history $\mathcal H_b$ of length $H$, archive of displaced parents, and adaptive search statistics. At initialization, the history repeats the initial frame. At each iteration, each population is sorted by its own key. Let $\sigma_b^t(i)$ be the pre-sort index of the individual at sorted index $i$. For every stored frame $h=1,\ldots,H$, the aligned history is $\widetilde{\mathcal H}_{b,h,i}^t=\mathcal H_{b,h,\sigma_b^t(i)}^t$. The aligned history provides the context for policy feedback, preserving the correspondence between each current individual and its stored history.

\subsubsection{Constraint-Aware Policy Feedback}

Each feasibility context determines both population selection and the feedback observed by the pretrained policy. CT maps its search preference to the scalar feedback interface of the pretrained optimizer, expressing objective progress within the admissible region and excess constraint violation outside it. Given the current threshold $\epsilon_b(t)$ and history $\mathcal H_b$, the feedback is
\begin{equation}
\label{eq:pota_feedback}
\psi_b(f,v_s)=
\begin{cases}
\widehat f,&v_s\leq\epsilon_b(t),\\
C_v+C_v\log(1+e/s_v),&v_s>\epsilon_b(t),
\end{cases}
\end{equation}
where $\widehat f$ is a bounded normalized objective, $e=[v_s-\epsilon_b(t)]_+$ is excess violation, and $s_v$ is its positive scale. Let $\zeta_f>0$ be a numerical scale floor, and let $c_f$ and $\sigma_f$ denote the median and population standard deviation of valid objectives in $\mathcal H_b$. We use $s_f=\max(\sigma_f,\zeta_f|c_f|,\zeta_f)$ and $\widehat f=\operatorname{clip}((f-c_f)/s_f,-C_f,C_f)$. The violation scale $s_v$ is the median of positive valid excesses, lower-bounded by $\zeta_f$, with unit scale if no positive excess exists. Normalization is shared across the input history window. At a fixed threshold and with common normalization parameters, if $v_s(\boldsymbol x)\leq\epsilon_b(t)<v_s(\boldsymbol y)$, then
\begin{equation}
\psi_b(\boldsymbol x)\leq C_f<C_v<\psi_b(\boldsymbol y),
\end{equation}
where $C_v>C_f>0$ and $\psi_b(\boldsymbol x)$ abbreviates $\psi_b(f(\boldsymbol x),v_s(\boldsymbol x))$. Within the admissible region, normalization and clipping are nondecreasing in $f$. Outside this region,
\begin{equation}
\frac{\partial\psi_b}{\partial e}=\frac{C_v}{s_v+e}>0,\qquad
\frac{\partial^2\psi_b}{\partial e^2}=-\frac{C_v}{(s_v+e)^2}<0.
\end{equation}
The feedback preserves admissibility priority and weak objective ordering within the admissible region, while increasing monotonically with excess violation outside it. Population selection uses the full candidate preference in Eq.~\eqref{eq:pota_order}, including objective comparisons when clipped feedback or equal violations yield ties.

To use this feedback with different pretrained optimizers, the adapter $\mathcal A_m$ for optimizer $m$ constructs the policy input $s^{(m)}$ from the selected donor $b^\star\in\{s,r\}$, its history, feedback, and internal state:
\begin{equation}
\label{eq:pota_adapter}
\begin{aligned}
s^{(m)}&=\mathcal A_m(\mathcal H_{b^\star},\psi_{b^\star},D,\xi_{b^\star}^{(m)}),\\
\widehat U&\sim\pi_\theta^{(m)}(\cdot\mid s^{(m)}).
\end{aligned}
\end{equation}
Here $\xi_{b^\star}^{(m)}$ represents any optimizer-specific internal state, which is empty for optimizers without such a state. The adapter preserves the pretrained proposal modules while accommodating their input representations. The population-history interface in Figure~\ref{fig:pota_framework} illustrates A2M, which uses the aligned population history; POM uses the latest population with its pretrained mixing and crossover modules, and LES and EvoTF use distribution updates with population-specific internal states. For the latter two models, internal states advance on learned operator invocations using the actual donor population and its feedback.

\subsubsection{Cooperative Population Evolution}

The population-specific adapter enables pretrained search under either feasibility preference. PG search complements these proposals by exploring the current donor population using adaptive differential evolution \citep{price2005de}. At each iteration, CT sorts both populations under their respective preferences, selects a donor context $b^\star\in\{s,r\}$ and invokes either the pretrained policy or PG search. The selected operator generates a batch $U_t=(\boldsymbol u_1,\ldots,\boldsymbol u_N)$ from the donor, where each $\boldsymbol u_i$ is expressed in unit-box coordinates. After evaluation, each proposal competes with the corresponding indexed individual in both sorted populations. Let $P_b^t=(\boldsymbol y_{b,1}^t,\ldots,\boldsymbol y_{b,N}^t)$ denote population $b$ after sorting. The threshold of each receiving population remains fixed throughout the batch:
\begin{equation}
\label{eq:pota_share}
\boldsymbol y_{b,i}^{t+N}=
\begin{cases}
\boldsymbol u_i,&\boldsymbol u_i\prec_{\epsilon_b(t)}\boldsymbol y_{b,i}^{t},\\
\boldsymbol y_{b,i}^{t},&\text{otherwise}.
\end{cases}
\end{equation}
The updated individual $\boldsymbol y_{b,i}^{t+N}$ is indexed before the next sorting operation. All comparisons use objective and search violation values in the original decision space. Both histories advance after each batch. Displaced parents enter the corresponding archive, which is uniformly truncated to capacity $N$. A single batch incurs $N$ FEs and permits up to $2N$ indexed replacements across the populations. For $B\geq N$, CT executes $T=\lfloor(B-N)/N\rfloor$ full proposal iterations and consumes $N(1+T)\leq B$ FEs, including initialization. Through shared updates, proposals from either operator can change the population states and feedback available to the pretrained policy at subsequent invocations.

Population selection uses $v_s$, and benchmark reporting uses $v_{\mathrm{rep}}$. The best-so-far solution $\boldsymbol x^\star$ is maintained over all valid evaluated candidates according to the ascending lexicographic order of $(v_{\mathrm{rep}},f)$. Feasible candidates are compared by objective value, while infeasible candidates are compared by reporting violation and then objective value. This solution is retained for benchmark reporting and terminal trajectory evaluation independently of population membership.

\subsubsection{Adaptive Coordination of Search}

Shared population evolution enables learned proposals to influence both feasibility contexts and provides new search states for subsequent policy invocations. CT adapts evaluation allocation to the progress achieved by each donor context and proposal operator. Donor selection draws on adaptive evaluation allocation \citep{huang2024dasde}, and operator selection uses probability matching \citep{gong2011adaptive}.

For donor selection, CT combines improvement of the best-so-far solution with the fraction of strict improvements over generating parents:
\begin{equation}
\label{eq:pota_branch_reward}
R_b=\lambda_R I_b^{\mathrm{imp}}+(1-\lambda_R)n_{\mathrm{succ}}/N,
\end{equation}
where $I_b^{\mathrm{imp}}\in\{0,1\}$ indicates improvement of the best-so-far solution and $n_{\mathrm{succ}}$ counts proposals that improve their generating parents under the strict preference $\prec_0$. Let $\bar R_b$ denote the mean reward over the last $W$ activations of population $b$, initialized to zero. After a uniform allocation period of fraction $q_w$ of the budget, the donor selection probability is
\begin{equation}
\label{eq:pota_branch_prob}
 p_b^{\mathrm{br}}=\frac{\beta}{2}+(1-\beta)\frac{\bar R_b}{\sum_j\bar R_j},
\end{equation}
where the sum is over the two populations and $\beta\in[0,1]$ controls the uniform component and $\lambda_R,q_w\in[0,1]$ are the reward weight and warm-up fraction. Uniform sampling is retained whenever the total reward is zero.

Since operator performance may depend on the feasibility context, operator selection is conditioned on the strictly feasible fraction $\phi_b$ of the donor population. The indicator $\chi=\mathbf1_{\{\phi_b\geq\kappa\}}$ distinguishes two donor feasibility regimes, with threshold $\kappa$. Let $Q_o=Q_{b,\chi,o}$ denote the quality of operator $o\in\{\mathrm L,\mathrm{PG}\}$ in the selected context, initialized to $Q_0$. The learned operator is selected with the probability defined in Eq.~\eqref{eq:pota_source_prob_main}, reproduced here for the complete CT algorithm:
\begin{equation}
\label{eq:pota_source_prob}
p_{\mathrm L}(b,\chi)=p_{\min}+(p_{\max}-p_{\min})\frac{Q_{\mathrm L}}{Q_{\mathrm L}+Q_{\mathrm{PG}}},
\end{equation}
and PG search with probability $1-p_{\mathrm L}(b,\chi)$. The bounds $p_{\min}$ and $p_{\max}$ specify the allowed allocation to learned proposals. A proposal receives credit when it strictly reduces positive search violation or improves the objective of a strictly feasible generating parent while retaining feasibility. Objective improvement is evaluated with tolerance $\zeta_f\max(1,|f_p|,|f_u|)$ for generating-parent and proposal objectives $f_p$ and $f_u$. With $r_o$ denoting the fraction of credited proposals in the donor batch, only the quality associated with the selected population, regime, and operator is updated using rate $\gamma$:
\begin{equation}
\label{eq:pota_credit}
Q_o\leftarrow(1-\gamma)Q_o+\gamma r_o.
\end{equation}
For generating parent $\boldsymbol y_i$ and evaluated proposal $\boldsymbol u_i$, donor reward counts strict preference improvements, $n_{\mathrm{succ}}=\sum_{i=1}^N\mathbf1_{\{\boldsymbol u_i\prec_0\boldsymbol y_i\}}$. Operator credit counts positive violation reductions or tolerance-qualified feasible objective improvements. Both quantities are computed against the generating parents, independently of acceptance by the receiving populations. With $\beta>0$ and $0<p_{\min}\leq p_{\max}<1$, both donor contexts and both operators have positive selection probabilities.

\subsubsection{Pretrained and Population-Guided Proposal Generation}

Adaptive allocation determines when the pretrained policy is invoked, and proposal credit also guides the displacement of its proposals. CT retains the pretrained proposal mechanism and adjusts its displacement scale to the search regions encountered under functional constraints. Let $\widehat{\boldsymbol u}_i$ denote a raw learned proposal after model-domain clipping and mapping to unit-box coordinates. The submitted proposal is
\begin{equation}
\label{eq:pota_displacement}
\boldsymbol u_i=\operatorname{clip}_{[0,1]^D}\bigl(\boldsymbol y_i+\alpha(\widehat{\boldsymbol u}_i-\boldsymbol y_i)\bigr),
\end{equation}
where $\boldsymbol y_i$ is the generating parent and $\alpha\in\mathcal D_\alpha$ is a batch-level displacement scale.

Each scale is initially tried $n_0$ times in index order. After these trials, CT maximizes a score inspired by the upper confidence bound (UCB) principle \citep{auer2002finite}:
\begin{equation}
\label{eq:pota_scale}
 Q_\alpha+\beta_\alpha\sqrt{\frac{\log(2+\sum_{a\in\mathcal D_\alpha}n_a)}{n_\alpha}},
\end{equation}
where $Q_\alpha$ is the scale quality, $n_\alpha$ is its selection count, and $\beta_\alpha$ weights exploration of displacement scales. Scale qualities are initialized to $Q_0$ and updated using the same exponential moving average as in~(\ref{eq:pota_credit}), with the learned batch's credit reward. The selected scale count is incremented. Displacement control requires no additional function evaluations.

PG search uses complementary differential mutation strategies \citep{price2005de,wang2019c2ode,trivedi2024udeiii} to explore the donor population and generate states that can be reused by pretrained search through shared updates. Given distinct population indices $a,b',c$ excluding target $i$, the first strategy uses current-to-rand/1 mutation:
\begin{equation}
\label{eq:pota_de1}
\boldsymbol v_i=\boldsymbol y_i+\xi_i(\boldsymbol y_a-\boldsymbol y_i)+F_i(\boldsymbol y_{b'}-\boldsymbol y_c),
\end{equation}
where $\xi_i\sim\mathcal U(0,1)$ is a scalar sampled for each target. The second uses a random base vector with $p$-best guidance and an archive, following principles used in JADE \citep{zhang2009jade}:
\begin{equation}
\label{eq:pota_de2}
\boldsymbol v_i=\boldsymbol y_a+F_i(\boldsymbol y_{i_{\mathrm{pb}}}-\boldsymbol y_a)+F_i(\boldsymbol y_{b'}-\widetilde{\boldsymbol y}_c),
\end{equation}
For the second strategy, the $p$-best index $i_{\mathrm{pb}}$ is sampled uniformly from the best $\max(2,\lceil q_pN\rceil)$ individuals under the donor population's current preference $\prec_{\epsilon_b(t)}$; $i_{\mathrm{pb}}=i$ is allowed. The base index $a$ is sampled from the population excluding $\{i,i_{\mathrm{pb}}\}$, and $b'$ excludes $\{i,i_{\mathrm{pb}},a\}$. The index $c$ is sampled from the concatenated population and archive, excluding the population indices $\{i,i_{\mathrm{pb}},a,b'\}$. These exclusions are index-based; archive entries with identical coordinates remain eligible. The first strategy uses its mutant without crossover, whereas the second applies binomial crossover with the target at rate $CR_i$, forcing at least one mutant coordinate. Both strategies repair bounds before evaluation.

Following ranking-based strategy adaptation in constrained DE \citep{trivedi2017ude,trivedi2024udeiii}, each population maintains cumulative strategy-success counts $C_1,C_2$, initialized to $C_0$. The donor is ranked according to its current preference $\prec_{\epsilon_b(t)}$. For target $i$, the strategy weights $(w_1(i),w_2(i))$ are $(w,1-w)$ in the better-ranked half and $(1-w,w)$ in the remaining half. The strategy probability is
\begin{equation}
\Pr(s_i=k)=\frac{C_k w_k(i)}{C_1w_1(i)+C_2w_2(i)},\qquad k\in\{1,2\}.
\end{equation}
Let $S_i=\mathbf1_{\{\boldsymbol u_i\prec_0\boldsymbol y_i\}}$ indicate strict success relative to the generating parent. This comparison uses zero threshold and no objective-improvement tolerance, so equal positive violations with a better objective also count as successes. Strict success is distinct from operator credit and from acceptance under the donor's current threshold. After each PG batch, $C_k$ is incremented by $\sum_i S_i\mathbf1_{\{s_i=k\}}$. Both counts are reset to $C_0$ if $\min(C_1,C_2)/(C_1+C_2)<q_{\mathrm{reset}}$.

Following the success-history adaptation principle of SHADE \citep{tanabe2013shade}, each population maintains mutation and crossover parameter memories of length $L_M$. A uniformly sampled memory entry provides the centers of a Cauchy distribution for $F_i$ and a normal distribution for $CR_i$, with spreads $\sigma_F$ and $\sigma_{CR}$, respectively. Values of $F_i$ are resampled until positive and capped at one, and $CR_i$ is clipped to $[0,1]$. Write $v_p=v_s(\boldsymbol y_i)$ and $v_u=v_s(\boldsymbol u_i)$, with corresponding objectives $f_p,f_u$. For each strictly successful proposal, define
\begin{equation}
 d_i=\begin{cases}[v_p-v_u]_+, & v_p>0,\\{}[f_p-f_u]_+, & v_p=0,\end{cases}\qquad
 w_i=\frac{\max(d_i,\zeta_w)}{\sum_{j:S_j=1}\max(d_j,\zeta_w)}.
\end{equation}
When at least one strict success occurs, the next memory entry is updated cyclically by
\begin{equation}
 M_F\leftarrow\frac{\sum_{i:S_i=1} w_i F_i^2}{\sum_{i:S_i=1} w_i F_i},\qquad
 M_{CR}\leftarrow\sum_{i:S_i=1} w_i CR_i.
\end{equation}
Successful proposals from both strategies contribute to both memories, including the sampled $CR_i$ of the first strategy, which does not use crossover. Without strict successes, neither the memories nor their pointer changes. Only the generating population's PG counts and memories are updated, and only on PG batches.

PG proposals use the reflect-random boundary repair procedure in our CCEF implementation \citep{li2024ccef}. For an out-of-bounds unit-box trial coordinate $y_{\mathrm{trial}}$, the reflection branch maps $y_{\mathrm{trial}}<0$ to $\min(-y_{\mathrm{trial}},1)$ and $y_{\mathrm{trial}}>1$ to $2-y_{\mathrm{trial}}$ if $2-y_{\mathrm{trial}}\geq0$, or to $1$ otherwise. The alternative branch assigns an endpoint in $\{0,1\}$. Reflection is selected with probability $p_{\mathrm{ref}}$; branch and endpoint choices are shared among coordinates of the same violation side within a candidate. The repair routine draws random numbers even when no coordinate requires repair. After donor selection, the batch of $F_i$ and $CR_i$ is sampled before operator selection; strategy selection occurs only on PG iterations.

Algorithm~\ref{alg:pota_search} summarizes the cooperative process. Shared population evolution links the proposal mechanisms throughout search and produces the trajectories used for policy adaptation. The hyperparameters are given in Section~\ref{sec:pota_impl}.

\begin{algorithm}[t]
\caption{Constraint-Aware Transfer (CT)}
\label{alg:pota_search}
\begin{algorithmic}[1]
\REQUIRE Problem, policy $\pi_\theta$, budget $B$, population size $N$, optional initial population $P_0$ and action recording with capacity $J$
\ENSURE Best-so-far solution $\boldsymbol x^\star$ and recorded learned actions when enabled
\STATE Sample $P_0$ if not supplied; evaluate $P_0$; initialize $\boldsymbol x^\star$; $t\gets N$
\STATE Copy $P_0$ into both populations; initialize histories, archives, qualities, counts, and PG parameter memories
\STATE Initialize action reservoir $\mathcal R$ when recording is enabled
\WHILE{$t+N\leq B$}
\STATE Compute and retain thresholds using~(\ref{eq:pota_epsilon}); sort and align both populations using~(\ref{eq:pota_order})
\STATE Select donor $b^\star$ using the allocation rule; prepare PG parameters
\STATE Determine $\chi$ and sample operator using~(\ref{eq:pota_source_prob}); save generating parents
\IF{learned operator}
\STATE Generate proposals via~(\ref{eq:pota_feedback}) and~(\ref{eq:pota_adapter}); advance the donor model state where applicable; record raw actions and replay information using reservoir sampling if enabled
\STATE Select scale and apply~(\ref{eq:pota_displacement})
\ELSE
\STATE Generate PG proposals via~(\ref{eq:pota_de1}) or~(\ref{eq:pota_de2}); repair boundaries
\ENDIF
\STATE Evaluate batch once; update $\boldsymbol x^\star$; $t\gets t+N$
\STATE Compute donor successes and update operator credit using~(\ref{eq:pota_credit})
\IF{learned operator}
\STATE Update selected scale quality and count
\ELSE
\STATE Update donor strategy counts and PG parameter memories using zero-threshold successes against generating parents
\ENDIF
\STATE Record donor reward from~(\ref{eq:pota_branch_reward})
\FOR{each receiving population $b\in\{s,r\}$}
\STATE Apply~(\ref{eq:pota_share}) with retained thresholds; update archive and history
\ENDFOR
\ENDWHILE
\STATE \textbf{return} $\boldsymbol x^\star$ and $\mathcal R$ when recording is enabled
\end{algorithmic}
\end{algorithm}

\subsection{Trajectory-Based Policy Adaptation}
\label{sec:method_grpo}

CT uses immediate proposal credit to coordinate search within each rollout. Through shared population evolution, learned actions also change the states from which later proposals are generated. POTA uses complete cooperative search outcomes to develop the pretrained policy through group-relative policy optimization (GRPO) \citep{shao2024deepseekmath}. The optimization problem, PG proposals and population transitions constitute the search environment. Table~\ref{tab:pota_adaptation_notation} summarizes the notation for policy adaptation.

\begin{table}[!ht]
\centering
\caption{Notation for trajectory-based policy adaptation.}
\label{tab:pota_adaptation_notation}
\small
\begin{tabularx}{\linewidth}{@{}lX@{}}
\toprule
Symbol & Description \\
\midrule
$\pi_\theta,\theta_{\mathrm{old}},\theta_{\mathrm{ref}}$ & Stochastic proposal policy, rollout parameters and stage reference parameters \\
$K,J$ & Rollouts per group and retained-action capacity per rollout \\
$\mathcal T_k,\mathcal R_k$ & Complete cooperative trajectory and retained learned-action indices \\
$I_k,r_k,A_k$ & Terminal outcome, group-relative utility and trajectory advantage \\
$\rho_{k,j},\bar\rho_{k,j}$ & Stabilized likelihood ratio and clipped ratio \\
$\widehat{\mathcal K}_{k,j},\mathcal L(\theta)$ & Local conditional KL regularizer and trajectory-averaged loss \\
\bottomrule
\end{tabularx}
\end{table}

\subsubsection{Learning from Cooperative Trajectories}

For each training problem, we collect a group of $K\geq2$ complete CT rollouts using common fixed rollout parameters $\theta_{\mathrm{old}}$ and shared environment initialization including the initial population, with independent policy random streams. Each trajectory $\mathcal T_k$ comprises the proposal batches generated by both operators, shared population updates and best-so-far solutions throughout the evaluation budget. Its terminal outcome is $I_k=(f_k,v_{\mathrm{rep},k})$, evaluated at the terminal best-so-far solution. Sampled learned batch actions provide the policy-learning records associated with the cooperative trajectory.

To compare terminal outcomes according to the constrained optimization requirements, let $\operatorname{cmp}(I_k,I_l)$ take values $1$, $-1$, or $0$ when $I_k$ is better, worse, or tied, respectively. Feasible outcomes take precedence; feasible pairs are compared by objective value and infeasible pairs by reporting violation. For two infeasible terminal outcomes, equal violations yield a tie in the trajectory comparison; incumbent maintenance additionally uses the objective to break such ties. Relative tolerances $\zeta_f$ and $\zeta_v$ define objective and violation ties, respectively, scaled by the maximum of one and the absolute magnitudes of the compared values. The group-relative utility and advantage are
\begin{equation}
\label{eq:pota_adv}
\begin{aligned}
 r_k&=\frac{1}{K-1}\sum_{l\ne k}\operatorname{cmp}(I_k,I_l),\\
 A_k&=\frac{r_k-\bar r}{\max(\operatorname{Std}_K(r),\zeta_A)}.
\end{aligned}
\end{equation}
Here $\bar r$ is the group mean, $\operatorname{Std}_K$ is the population standard deviation, and $\zeta_A>0$ stabilizes normalization. Antisymmetry of the comparator yields
\begin{equation}
\sum_{k=1}^K r_k=\frac{1}{K-1}\sum_{k<l}\big[\operatorname{cmp}(I_k,I_l)+\operatorname{cmp}(I_l,I_k)\big]=0.
\end{equation}
Consequently $\bar r=0$. If the comparison induces a strict total order, a trajectory with rank $q_k$ (rank one is best) has $K-q_k$ wins and $q_k-1$ losses, giving $r_k=(K+1-2q_k)/(K-1)$. The utility expresses relative constrained performance through wins, losses and ties on a common problem. Uniform reservoir sampling retains up to $J$ learned batch actions per trajectory for policy updates. Let $\mathcal R_k$ denote the set of retained invocation indices. Each retained action receives $A_k$, connecting the recorded learned search behavior to the outcome of the complete cooperative trajectory.

\subsubsection{Stochastic Proposal Policy}

Updating the policy from recorded actions requires their likelihoods under the rollout and current policies. The stochastic policy interface defines these likelihoods for each pretrained optimizer. For A2M and POM, an action $a$ contains a continuous mutation latent $a^{\mathrm{mut}}$ and a conditional categorical crossover mask $a^{\mathrm{cross}}$. Given the policy input $s=s^{(m)}$ and auxiliary randomness $\omega$, the joint log likelihood factorizes as
\begin{equation}
\label{eq:pota_logp}
\begin{aligned}
\log\pi_\theta(a\mid s,\omega)
&=\log p_\theta(a^{\mathrm{mut}}\mid s,\omega)\\
&\quad+\log p_\theta(a^{\mathrm{cross}}\mid s,a^{\mathrm{mut}},\omega).
\end{aligned}
\end{equation}
For A2M and POM, each mutation coordinate is sampled independently from $\mathcal N(\mu_{\theta,i,d},\sigma_d^2)$ conditional on its policy input and auxiliary randomness. The scale is $\sigma_d=\max(\lambda_\sigma\operatorname{Std}_i(z_{i,d}),\sigma_{\min})$, where $\boldsymbol z$ contains the donor's model coordinates. The crossover mask is sampled from $\operatorname{Cat}(\operatorname{softmax}(\boldsymbol l_{\theta,i,d}(s,\boldsymbol a^{\mathrm{mut}},\omega)))$. The means and logits are produced by the pretrained modules. For A2M and POM, the sampled standard deviations are stored with each action and reused in both current-policy and reference-policy replay. A learned action corresponds to a full proposal batch, and each log likelihood term in~(\ref{eq:pota_logp}) sums the corresponding coordinate-level log probabilities over $i$ and $d$. LES and EvoTF expose diagonal Gaussian proposal distributions with model-specific means and scales.

Each retained action is stored with its policy input, optimizer state where applicable, auxiliary randomness and rollout likelihood. Likelihoods for policy updates are evaluated at the original sampled action, with clipping, box mapping and displacement control treated as environment transformations.

\subsubsection{Group-Relative Policy Optimization}

Given the recorded learned actions and their trajectory advantages, the policy is updated through a clipped group-relative objective. For a retained learned invocation $j$ in rollout $k$, let $\ell_{\theta,k,j}$ and $\ell_{\mathrm{old},k,j}$ denote its log likelihoods under the current and rollout policies, evaluated at the recorded policy input and auxiliary randomness. For numerical stability, the importance ratio is $\rho_{k,j}=\exp(d_{k,j})$, where $d_{k,j}$ is the log-likelihood difference $\ell_{\theta,k,j}-\ell_{\mathrm{old},k,j}$ clipped to $[-C_\rho,C_\rho]$. The surrogate uses a separate clipped ratio $\bar\rho_{k,j}=\operatorname{clip}(\rho_{k,j},1-\eta,1+\eta)$. The group-relative objective uses the trajectory advantage to update the recorded learned actions while regularizing deviation from the reference policy:
\begin{equation}
\label{eq:pota_grpo}
\begin{aligned}
\mathcal L(\theta)&=\frac1K\sum_{k=1}^K\frac1{|\mathcal R_k|}\sum_{j\in\mathcal R_k}L_{k,j},\\[2pt]
L_{k,j}&=-\mathcal J_{k,j}^{\mathrm{clip}}+\lambda_{\mathrm{KL}}\widehat{\mathcal K}_{k,j}.
\end{aligned}
\end{equation}
Here $\mathcal J_{k,j}^{\mathrm{clip}}=\min(\rho_{k,j}A_k,\bar\rho_{k,j}A_k)$ is the clipped surrogate, and $\widehat{\mathcal K}_{k,j}$ is the local conditional KL regularizer relative to the reference policy $\theta_{\mathrm{ref}}$. The reference is fixed at the start of a training stage, while $\theta_{\mathrm{old}}$ is refreshed for each group of rollouts.

Let $n_k^{\mathrm L}$ count learned invocations in the complete trajectory $\mathcal T_k$ and $m_k=\min(J,n_k^{\mathrm L})>0$. Uniform reservoir sampling retains each invocation with probability $m_k/n_k^{\mathrm L}$. For fixed $\theta$ and a fixed complete group of trajectories $\mathcal T=(\mathcal T_1,\ldots,\mathcal T_K)$, the replay average satisfies
\begin{equation}
\mathbb E_{\mathcal R_k}\!\left[\left.\frac{1}{m_k}\sum_{j\in\mathcal R_k}L_{k,j}\,\right|\,\mathcal T\right]=\frac{1}{n_k^{\mathrm L}}\sum_{j=1}^{n_k^{\mathrm L}}L_{k,j}.
\end{equation}
This identity follows by writing the sampled sum with inclusion indicators and taking their expectations. The identity establishes unbiased subsampling of the recorded action loss at fixed parameters; the outer average gives each rollout equal weight. The resulting objective is a trajectory-weighted local policy surrogate evaluated at recorded states. 

For A2M and POM, the local regularizer combines Gaussian and categorical KL terms evaluated at the stored policy input, latent, and auxiliary randomness. Define $\Delta\mu_{i,d}=\mu_{\theta,i,d}-\mu_{\mathrm{ref},i,d}$ and let $P_{i,d}$ and $P^{\mathrm{ref}}_{i,d}$ denote the current and reference categorical distributions, respectively. Then
\begin{equation}
\widehat{\mathcal K}_{k,j}=\sum_{i,d}\left[\frac{(\Delta\mu_{i,d})^2}{2\sigma_d^2}+D_{\mathrm{KL}}(P^{\mathrm{ref}}_{i,d}\|P_{i,d})\right].
\end{equation}
The conditional categorical term uses the recorded mutation latent. In the joint reference-to-current KL, this conditional term would be averaged over mutation latents drawn from the reference distribution. The local regularizer above evaluates it at the recorded latent. For LES and EvoTF, the regularizer uses the local reference-to-current KL between diagonal Gaussian distributions with model-specific means and scales, evaluated at recorded search states. For scalar Gaussian distributions, the general directional identity is
\begin{equation}
D_{\mathrm{KL}}(\mathcal N(\mu_1,\sigma_1^2)\|\mathcal N(\mu_2,\sigma_2^2))=\log\frac{\sigma_2}{\sigma_1}+\frac{\sigma_1^2+(\mu_1-\mu_2)^2}{2\sigma_2^2}-\frac12.
\end{equation}
This identity applies coordinatewise to diagonal Gaussian distributions.

A group contributes to learning when every rollout contains recorded actions and at least one advantage is nonzero. All pretrained policy parameters are eligible for updates; gradients pass through the likelihood of the recorded learned actions at fixed search states. Each group permits up to $S$ Adam steps with learning rate $\lambda_{\mathrm{lr}}$ and gradient-norm bound $G_{\max}$. The mean local KL from the rollout policy controls the extent of the policy update:
\begin{equation}
\overline{\mathcal K}_{\mathrm{old}}=\frac1K\sum_{k=1}^K\frac1{|\mathcal R_k|}\sum_{j\in\mathcal R_k}\widehat{\mathcal K}_{\mathrm{old},k,j}.
\end{equation}
Each action-level KL sums the coordinate terms of the full proposal batch; log likelihoods use the same batch-level convention. For A2M and POM, the group ends when the mean old-policy local KL before an Adam step exceeds $\Delta_{\mathrm{KL}}$. For LES and EvoTF, finite distributions and the old-policy KL are additionally checked after a proposed step; an invalid step leaves the preceding parameters and optimizer state unchanged.

Algorithm~\ref{alg:pota_train} summarizes adaptation. During evaluation, the adapted policy remains fixed while CT search statistics evolve. Training and validation protocols are specified in Section~\ref{sec:rq_adaptation}.

\begin{algorithm}[t]
\caption{Trajectory-Based Policy Adaptation in POTA}
\label{alg:pota_train}
\begin{algorithmic}[1]
\REQUIRE Initial policy $\theta_0$, training problems, validation protocol
\ENSURE Adapted policy parameters
\STATE Initialize $\theta\gets\theta_0$; freeze reference $\theta_{\mathrm{ref}}\gets\theta_0$
\FOR{each scheduled training problem}
\STATE Set $\theta_{\mathrm{old}}\gets\theta$; initialize the shared initial population
\FOR{$k=1,\ldots,K$}
\STATE Run Algorithm~\ref{alg:pota_search} under $\theta_{\mathrm{old}}$ using the shared initial population and action recording; obtain $I_k$ from $\boldsymbol x^\star$ and retain $\mathcal R_k$
\ENDFOR
\STATE Compute advantages using~(\ref{eq:pota_adv})
\IF{all replay sets are nonempty and advantages are nonzero for at least one rollout}
\STATE Replay recorded actions and reference distributions
\FOR{at most $S$ steps}
\STATE Compute loss~(\ref{eq:pota_grpo}) and old-policy local KL
\IF{mean old-policy local KL exceeds $\Delta_{\mathrm{KL}}$}
\STATE \textbf{break}
\ENDIF
\STATE Clip gradient norm; update $\theta$ with Adam
\IF{LES or EvoTF}
\STATE Check post-update stability and restore the preceding parameters and optimizer state if the check fails
\ENDIF
\ENDFOR
\ENDIF
\STATE Evaluate the current policy according to the scheduled validation protocol
\ENDFOR
\STATE \textbf{return} $\theta$
\end{algorithmic}
\end{algorithm}

\section{Detailed Experimental Protocols and Results}
\label{sec:experiments}

This appendix specifies the common evaluation protocol, then follows the three research questions in the main paper to explain the deployment, search-value controls, and adaptation experiments. Additional benchmark comparisons complete the evaluation of POTA-A2M.

\subsection{Experimental Setup}
\label{sec:exp_setup}

\subsubsection{Benchmarks and Evaluation Protocol}
The evaluation covers three IEEE Congress on Evolutionary Computation (CEC) constrained optimization suites, high-dimensional CEC2010 problems, large-scale constrained optimization tasks, and BBOB-constrained. The benchmarks differ in objective landscapes, constraint structures, and problem dimensions.

\textbf{CEC2006.} CEC2006~\citep{pota_cec2006} comprises 24 constrained nonlinear optimization problems in their native dimensions, with diverse objective functions and combinations of inequality and equality constraints. We evaluate all 24 problems using $5\times10^5$ candidate FEs per run.

\textbf{CEC2010.} CEC2010~\citep{pota_cec2010} comprises 18 scalable constrained optimization functions with diverse objective landscapes and constraint structures, including shifted and rotated problems. We evaluate all 18 functions at 10D and 30D, yielding 36 problem instances. To further examine scalability, we evaluate five functions (C02, C05, C09, C14, and C18) at 200D and 500D, yielding ten additional instances. The evaluation budget is $20{,}000D$ candidate FEs per run at each dimension.

\textbf{CEC2017.} CEC2017~\citep{pota_cec2017} comprises 28 constrained optimization functions spanning different objective landscapes and constraint structures, including separable and nonseparable problems. We evaluate all functions at 10D, 30D, 50D, and 100D, yielding 112 problem instances, with $20{,}000D$ candidate FEs per run.

\textbf{Large-scale constrained optimization (LSC).} The LSC benchmark~\citep{xu2021LSC} is designed to evaluate large-scale constrained optimization with modular, imbalanced, and overlapping variable components. Our evaluation covers 12 tasks, one at 900D and eleven at 1000D, with $3\times10^6$ candidate FEs per run.

\textbf{BBOB-constrained.} The COCO \texttt{bbob-constrained} suite~\citep{pota_bbobconstrained,hansen2021bbob-coco} comprises 54 nonlinearly constrained test functions with varying numbers of active and inactive constraints. We evaluate 15 instances per function at each of 5D, 10D, 20D, and 40D, yielding 3,240 instances, with $20{,}000D$ joint candidate FEs and one run per instance. Appendix~\ref{sec:app_bbob} specifies the evaluation and ranking protocol.

\textbf{Evaluation protocol.} The main comparison on the 172 CEC problem instances uses 25 independent runs per instance with common seeds across methods. The high-dimensional CEC2010 and LSC comparisons use three independent runs per instance with common seeds across methods. Most auxiliary experiments also use three runs per instance. CEC2006/2010 use the original C oracle libraries and CEC2017 uses the Python benchmark implementation. Each candidate evaluation is counted once, including initialization and nonfinite oracle outputs; the latter are assigned penalty values and excluded from updates of the best-so-far solution. Comparators within each evaluation campaign share the FE cap, bounds, oracle, and reporting violation definition.

\subsubsection{Pretrained Optimizers}
\label{sec:pretrained_optimizers}

We evaluate four pretrained optimizers representing different approaches to acquiring reusable search strategies from optimization experience.

\textbf{A2M} \citep{yao2026am} acquires search strategies through trajectory imitation and subsequent optimization feedback. Its proposal mechanism uses historical population information to generate new candidates.

\textbf{POM} \citep{li2024pom} learns transferable population-based search strategies across optimization problems through pretrained mixing and crossover modules. We use the POM M release.

\textbf{LES} \citep{lange2023les} learns update rules for evolution strategies through meta-learning, enabling learned adaptation of search distributions. We use LES v1.

\textbf{EvoTF} \citep{lange2024evotf} learns evolutionary search behavior from optimization trajectories using a Transformer-based architecture. We use the small EvoTF model.

LES and EvoTF use the released model weights and implementations from \texttt{evosax}~\citep{lange2022evosax}. A2M is used for detailed proposal analysis and comparisons with constrained optimizers.

\subsubsection{Policy and Deployment Configurations}

Original denotes the initial pretrained policy, Stage I denotes the policy adapted through cooperative search on synthetic constrained problems, and Stage II denotes continued adaptation from Stage I. GRPO is the policy update algorithm used in both stages. Original + CT and Stage I + CT deploy the respective policies within cooperative search. POTA-A2M denotes Stage I + CT with A2M. Rank denotes independent learned search with feasibility-based selection and rank feedback. Standalone denotes objective-driven search without explicit constraint handling, and A2M-only denotes independent A2M search with constraint handling. These configurations are used consistently in the transfer, proposal analysis and adaptation experiments.

\subsubsection{Compared Constrained Optimizers}
\label{sec:compared_methods}

The overall performance evaluation includes ten constrained evolutionary optimizers representing different approaches to objective improvement, feasibility exploration, and adaptive search.

\textbf{$\epsilon$MAg-ES} \citep{hellwig2018mages} combines matrix adaptation with epsilon-level constraint handling and gradient-based repair to guide evolution strategies in constrained search spaces.

\textbf{LSHADE44} \citep{polakova2017lshade44} extends success-history-based adaptive differential evolution with competing search strategies and population size reduction for constrained optimization.

\textbf{C2oDE} \citep{wang2019c2ode} employs complementary trial-vector generation strategies to address different search requirements associated with objective improvement and constraint satisfaction.

\textbf{COCC-DE} \citep{xu2021coccde} coordinates objective and constraint optimization through cooperative coevolution, exploiting their structural characteristics in large-scale constrained problems.

\textbf{CL-SRDE} \citep{stanovov2024clsrde} incorporates success-rate-based parameter adaptation and linear population size reduction into differential evolution for constrained optimization.

\textbf{SAPDE} \citep{pan2025stage} uses a stage-based adaptive penalty method that adjusts penalty coefficients according to overall search trends.

\textbf{AMaOTCO} \citep{li2025amaotco} adaptively transforms constrained optimization problems into multiobjective or many-objective formulations, using auxiliary objectives to coordinate objective improvement and constraint satisfaction.

\textbf{DAS-DE} \citep{huang2024dasde} dynamically allocates function evaluations between objective optimization and constraint violation minimization according to correlation information.

\textbf{RDEx} \citep{tao2026rdexcsop} incorporates feasibility-aware search and adaptive epsilon-level ranking into reconstructed differential evolution for constrained single-objective optimization.

\textbf{RDE26}\footnote{\label{fn:rde26}Source code: \url{https://github.com/SichenTao/RDE26}.} is the constrained single-objective variant of the reconstructed differential evolution framework developed for the 2026 IEEE WCCI/CEC numerical optimization competition.

The constrained optimizers use Python implementations based on their original papers and available source code. The dagger in Table~\ref{tab:icml_ranks} identifies the local reproductions of SAPDE, AMaOTCO and DAS-DE. All compared methods use the common oracle, bounds, FE cap, and solution reporting protocol within each benchmark cohort. The BBOB-constrained comparison additionally includes FROFI \citep{wang2016frofi}, which incorporates objective information into feasibility-based selection; CORCO \citep{wang2020corco}, which exploits correlations between constraints and the objective; CCEF \citep{li2024ccef}, which combines competitive and cooperative constraint-handling techniques; HECO-DE \citep{xu2019hecode}, which uses helper and equivalent objectives; and DeCODE \citep{pota_decode2021}, which decomposes the constraint-handling task. C2oDE, SAPDE, and COCC-DE are shared with the main CEC comparison.

\subsubsection{Performance Measures}
\label{sec:performance_measures}
Feasibility rate (FR) is the percentage of runs whose returned solution satisfies $v_{\mathrm{rep}}=0$. Let $\phi$ denote the feasible fraction for a problem and let bars indicate run means. CEC2006 ranks configurations by the lexicographic key $(-\phi,\bar v_{\mathrm{rep}},\bar f)$. CEC2010 uses the key
\begin{equation}
\kappa_{10}=\begin{cases}(0,\bar f),&\phi=1,\\(1,-\phi),&0<\phi<1,\\(2,\bar v_{\mathrm{rep}}),&\phi=0.\end{cases}
\end{equation}
CEC2017 averages ranks under the CEC2006 key and the key $(v_{\mathrm{med}},f_{\mathrm{med}})$ of the feasibility-priority median solution, selected at index $\lfloor R/2\rfloor$ (zero-based) among $R$ sorted runs. Both median values come from the same representative solution in the feasibility-priority ordering. For a comparison set $\mathcal A$ and key $j$, the competition rank for a problem instance is $r_a^{(j)}=1+\sum_{b\in\mathcal A\setminus\{a\}}\mathbf1_{\{\kappa_b^{(j)}<\kappa_a^{(j)}\}}$. Average rank (AR) is the arithmetic mean of problem-level ranks; each problem instance has equal weight. Wins, losses, and ties ($+/-/=$) use the same rules applied to the two-method panel. For CEC2017, a tie in the averaged pairwise ranks may therefore arise when the two ranking criteria favor different methods. +/-/= counts are descriptive problem-level comparisons under these ranking rules. For the high-dimensional CEC2010 and LSC cohorts, we use the CEC2006 ranking key. FR is pooled over the specified runs. The sample standard deviation uses denominator $R-1$. Ranks and highlighting are computed from unrounded statistics; equal displayed objective or violation values can therefore correspond to distinct ranks. Appendix~\ref{app:detailed_benchmarks} reports the final objective and reporting-violation means and sample standard deviations over all returned solutions, including infeasible outcomes, together with FR and problem ranks. Objective statistics are interpreted jointly with CV and FR.

\subsubsection{Hyperparameter Settings}
\label{sec:pota_impl}

\textbf{Feasibility contexts and feedback.} CT uses population size $N=100$, history length $H=5$, and CEC equality tolerance $\delta=10^{-4}$. The relaxed feasibility threshold is configured with $q_0=0.8$, $\tau=0.8$, and $\nu=3$. Policy feedback uses $C_f=10$, $C_v=20$, and $\zeta_f=10^{-8}$. The archive capacity is $N$.

\textbf{Adaptive allocation and displacement.} Donor selection uses $W=10$, $q_w=0.1$, $\beta=0.1$, and $\lambda_R=0.5$. Operator selection uses $\kappa=0.5$, $p_{\min}=0.05$, $p_{\max}=0.35$, $Q_0=0.1$, and $\gamma=0.1$. Learned proposal displacement uses $\mathcal D_\alpha=\{0.25,0.5,1\}$, $n_0=3$, and $\beta_\alpha=0.05$.

\textbf{Population-guided search.} PG search uses $L_M=5$, initial memory centers $M_F=0.5$ and $M_{CR}=0.9$, $\sigma_F=\sigma_{CR}=0.1$, $q_p=0.2$, $C_0=2$, $w=0.9$, and $q_{\mathrm{reset}}=0.1$. The improvement weight floor is $\zeta_w=10^{-12}$ and the boundary repair probability is $p_{\mathrm{ref}}=0.5$.

\textbf{Trajectory-based policy adaptation.} Policy adaptation uses $K=4$, $J=16$, $\zeta_v=10^{-12}$, $\zeta_A=10^{-8}$, $\lambda_\sigma=0.05$, $\sigma_{\min}=10^{-3}$, $C_\rho=60$, $\eta=0.1$, $\lambda_{\mathrm{KL}}=0.02$, $\Delta_{\mathrm{KL}}=0.03$, $S=3$, $\lambda_{\mathrm{lr}}=10^{-7}$, and $G_{\max}=0.5$. Adam uses moment coefficients $(0.9,0.999)$, numerical constant $10^{-8}$, and zero weight decay. These are the common CT and policy adaptation settings. Model-specific settings and experimental variants are described in the corresponding sections.

\subsubsection{Computational Implementation}
\label{sec:pota_compute}

Experiments use two Intel Xeon Platinum 8336C processors and eight NVIDIA RTX A6000 GPUs (48 GB each). A2M and POM use PyTorch 2.5.1; LES and EvoTF use JAX 0.5.3 with the released \texttt{evosax} implementation. A2M, POM, and LES contain 7,953,089, 202,329, and 246 trainable parameters, respectively.

\subsection{Transferring Pretrained Search (RQ1)}
\label{sec:rq_transfer}

RQ1 examines whether pretrained search capabilities can be reused under functional constraints with fixed policy parameters. The three deployment configurations progressively introduce feasibility-based selection and cooperative search, connecting the search mismatch in the introduction to the design of CT.

\subsubsection{Deployment Configurations}
We compare three deployments of each original policy on 172 CEC problem instances with three independent runs per instance and common seeds across deployments (516 runs per deployment and optimizer). \emph{Original} uses objective-driven standalone search without explicit constraint handling. \emph{Original + Rank} orders candidates by $(v_s,f)$ and maps zero-based minimum-competition ranks to $[0,1]$ by division by $\max(1,n-1)$, where $n$ is the number of entries ranked. A2M ranks its aligned history and POM the latest population; both use index-wise greedy replacement under feasibility priority. LES and EvoTF retain their distribution-state updates and advance the evaluated population to the new batch. Rank uses only learned proposals. \emph{Original + CT} uses the cooperative search of Section~\ref{sec:method_search}, with strict and relaxed populations, shared evaluations and adaptive coordination of pretrained and PG search. Table~\ref{tab:pota_transfer} presents the aggregate and suite-level comparisons.

\subsection{Retained Search Value (RQ2)}
\label{sec:rq_behavior}

RQ2 examines the objective-search capabilities retained by pretrained policies within the feasibility contexts established in RQ1. We first measure objective improvements produced by learned proposals, then use proposal, weight and structural controls to examine their contribution to cooperative search performance.

\subsubsection{Objective Gains from Pretrained Search}
\label{sec:proposal_attribution}
We trace proposals together with their actual generating parents within cooperative search. Proposal attribution covers the 172 CEC problem instances and excludes initialization from proposal denominators. Let $o\in\{\mathrm L,\mathrm{PG}\}$ identify the proposal operator and $n_o$ be its number of evaluated proposals. Acceptance success rate (ASR) denotes the fraction of proposals accepted by at least one population, counting each child once. Feasible-pair coverage is the fraction for which both parent and child have finite, nonsentinel objective and constraint values and zero reporting violation. Let $\mathcal V_o$ denote this set of pairs. We measure normalized positive feasible objective gain (FGain) per evaluated proposal as
\begin{equation}
\label{eq:pota_fgain}
G_o=\frac{1}{n_o s_{f,0}}\sum_{(\boldsymbol x,\boldsymbol u)\in\mathcal V_o}[f(\boldsymbol x)-f(\boldsymbol u)]_+,
\end{equation}
where the normalization scale $s_{f,0}=\max\{\operatorname{Std}(f_0),\zeta_f|\operatorname{median}(f_0)|,\zeta_f\}$ is fixed from valid initialization objectives $f_0$. All evaluated proposals remain in the denominator, and the positive objective improvements are counted irrespective of subsequent selection. ASR and coverage are pooled over the attribution runs; FGain is macro-averaged over problem instances. Table~\ref{tab:pota_fgain} reports ASR and coverage for Stage I + CT and FGain for Original + CT and Stage I + CT on all 172 problem instances.

For proposals from a fixed run, with a common initialization scale $s_{f,0}$, regard $\mathcal V_o$ as an indexed collection of evaluated pairs. Let $\mathcal V_o^+$ contain its pairs with $f(\boldsymbol u)<f(\boldsymbol x)$. For nonempty denominators, Eq.~\eqref{eq:pota_fgain} factors as
\begin{equation}
G_o=\underbrace{\frac{|\mathcal V_o|}{n_o}}_{\mathrm{Cov}_o}\,\underbrace{\frac{|\mathcal V_o^+|}{|\mathcal V_o|}}_{P_o^+}\,\underbrace{\frac{\sum_{(\boldsymbol x,\boldsymbol u)\in\mathcal V_o^+}(f(\boldsymbol x)-f(\boldsymbol u))}{|\mathcal V_o^+|s_{f,0}}}_{\mu_o^+}.
\end{equation}
The factors quantify feasible-pair coverage, conditional improvement frequency and mean normalized improvement magnitude. For $n_o>0$, $G_o=0$ when the positive-gain set is empty. Conditional factors are defined when their denominators are positive. The identity is evaluated within each run; reported coverage is pooled, and FGain is averaged over problem instances. Table~\ref{tab:pota_fgain} shows that Original + CT and Stage I + CT retain comparable aggregate objective gains from learned proposals, with their relative gains varying across problem groups. These gains motivate the proposal and population controls below. Calls in Table~\ref{tab:pota_a2m_suites} measures the pooled fraction of post-initialization batches generated by the adapted policy.

\subsubsection{Contribution of Learned Proposals}
\label{sec:de_controls}
To examine how learned proposals contribute to complete cooperative search outcomes, we compare three proposal configurations under the common population size and FE budget. Single-strategy PG retains the two feasibility contexts and uses only the current-to-rand/1 strategy in Eq.~\eqref{eq:pota_de1}. Adaptive PG-only retains the population organization, shared updates, donor selection and adaptive PG mechanisms of CT, with all batches generated by PG search. PG replacement uses PG proposals at the learned-operator invocations of the reference configuration under the same donor and operator invocation schedule. Table~\ref{tab:pota_generators} reports 61/57/54 for POTA-A2M against Adaptive PG-only and 71/56/45 for Learned + PG against PG replacement, connecting the proposal-level objective gains to complete search performance.

\subsubsection{Effect of Pretrained Weights}
\label{sec:weight_ablation}
We compare randomly initialized A2M (Random + CT) with Original + CT and Stage I + CT on the 36 CEC2010 instances. Original + CT achieves 9/3/6 at 10D and 7/9/2 at 30D against Random + CT. Stage I + CT achieves 11/1/6 and 8/8/2, respectively. The aggregate comparisons are 16/12/8 and 19/9/8 (Table~\ref{tab:pota_generators}). The pretrained-weight comparison favors Original at 10D and Random at 30D, while the adapted policy achieves a positive overall win balance and equal wins and losses at 30D.

\subsubsection{Population Organization and Operator Selection}
\label{sec:rq_utilization}
We hold the Stage I A2M policy and candidate-evaluation budget fixed to examine the mechanisms that organize opportunities for pretrained search. \emph{Strict-only} and \emph{Relaxed-only} each retain one $N$-member population with its corresponding threshold in Eq.~\eqref{eq:pota_epsilon}, preserving operator selection, displacement control and strict reporting priority. \emph{No shared updates} allows only the donor population to accept the evaluated batch, while both history clocks advance. \emph{Uniform donor selection} replaces Eq.~\eqref{eq:pota_branch_prob} with probability $1/2$ for each context. Fixed-probability variants replace Eq.~\eqref{eq:pota_source_prob} with learned-call probabilities of 0.1, 0.2 or 0.3, retaining donor selection and displacement-scale credit. The single-population and dual-population variants maintain $N$ and $2N$ individuals, respectively. Table~\ref{tab:pota_ablation} connects these design choices to terminal constrained optimization performance.

\subsubsection{Alternative Learned-Search Designs}
\label{sec:alternative_designs}

We further examine whether modifying pretrained proposals directly can develop effective constrained search behavior. The first three variants initialize from the Original A2M policy and train on 24 synthetic problems at $D\in\{2,5,10,30,50,100\}$, with 12 validation and six separate synthetic test problems. Four rollouts per problem use $\max(100{,}000,20{,}000D)$ FEs, totaling $64$ million training rollout FEs. These variants retain the two populations, shared updates, donor selection and displacement control, and invoke the learned policy for every batch. Their proposal mechanisms differ as follows.

\emph{Dual-population A2M} uses the A2M mutation and crossover modules directly. \emph{A2M with PG fusion} constructs $\boldsymbol d_i=\boldsymbol z_i+F_{\mathrm{mix}}(\boldsymbol z_a-\boldsymbol z_b)$ from distinct donors excluding target $i$, then replaces the mutation mean by
\begin{equation}
\boldsymbol\mu'_i=(1-\lambda_{\mathrm{mix}})\boldsymbol\mu_i+\lambda_{\mathrm{mix}}\boldsymbol d_i,
\end{equation}
with $F_{\mathrm{mix}}=0.5$ and $\lambda_{\mathrm{mix}}=0.25$, followed by action generation and crossover. Only the fused candidate is evaluated. \emph{A2M with constraint encoding} augments the fitness embeddings with a $5\to32\to256$ SiLU encoder, whose inputs are normalized log violation, strict-feasibility indicator, normalized relaxed threshold, budget progress, and population feasible fraction. Its output layer is zero-initialized; the first two training groups update the encoder, and subsequent groups update all parameters.

The remaining two alternatives use the 16-problem Stage I training protocol described in Section~\ref{sec:rq_adaptation} ($60.8$ million FEs). Both use a single relaxed population of $N$ members without operator selection, displacement control, archives, or PG parameter adaptation. \emph{Relaxed A2M} generates proposals from A2M, whereas \emph{A2M with learned differences} augments the mutation mean with a learned differential term,
\begin{equation}
\boldsymbol\mu'_i=\boldsymbol\mu_i+\boldsymbol d_i\odot\tanh\!\left(W_d[\boldsymbol z_i,\boldsymbol\mu_i,\boldsymbol d_i]+b_d\right),
\end{equation}
where $\boldsymbol d_i=\boldsymbol z_a-\boldsymbol z_b$ and the coordinate-shared linear layer has three weights and one bias, initialized to zero. Auxiliary donor indices are retained through replayable randomness. Table~\ref{tab:pota_alternatives} compares the resulting trained designs under the common CEC evaluation budget.

\subsubsection{Comparison with A2M-only Training}
\label{sec:a2m_only_training}
We compare constrained search capabilities developed through independent A2M search and cooperative search. Independent adaptation starts from the Original A2M policy and uses GRPO on 112 synthetic training problems. Its search environment uses one population with strict feasibility rules, without PG proposals, relaxed thresholds, operator credit or displacement control. Original and the independently adapted policy are evaluated in this A2M-only configuration. POTA-A2M uses the cooperative environment for adaptation on 16 synthetic problems and for evaluation. Table~\ref{tab:pota_alternatives} reports the system-level comparisons. Section~\ref{sec:cross_environment} compares the adapted policies within common deployment environments.

\subsection{Learning from Cooperative Search (RQ3)}
\label{sec:rq_adaptation}

RQ3 examines how cooperative search experience develops the pretrained policy. The population states and terminal outcomes generated during CT provide the learning experience, and the resulting policies are evaluated within CT and independent search. Continued adaptation examines generalization to function families excluded from Stage II training.

\subsubsection{Adaptation Protocol}
Stage I starts from Original and uses 16 synthetic constrained training problems, eight validation problems and four separate synthetic test problems, distributed across $D\in\{10,30,50,100\}$ (four, two, and one per dimension). The synthetic objectives include unimodal, multimodal, hybrid and rugged functions; feasible geometries include ellipsoids, islands, shells, $\ell_p$ balls and stepped bands, with separable and coupled variable structures. Synthetic equalities use their specified tolerance $\tau_h$ through the normalized inequality $|h|/\tau_h-1\leq0$.

We collect $K=4$ complete rollouts per training problem at $20{,}000D$ FEs per rollout, yielding 16 scheduled training groups, 64 rollouts and $60.8\times10^6$ training rollout FEs. Policy updates follow the action likelihood and group-relative objective of Section~\ref{sec:method_grpo} with the settings in Section~\ref{sec:exp_setup}. For both A2M and POM, 10 of the 16 training groups yield nonzero trajectory advantages, and 10 Adam steps are recorded for each optimizer. The reported training rollout FEs include all collected rollouts, irrespective of whether they contribute to parameter updates. Synthetic validation occurs every four groups. The transfer environment in Section~\ref{sec:rq_transfer} is also used to evaluate the Original and Stage I policies, with fixed policy parameters and evolving CT search statistics.

\subsubsection{Adaptation across Optimizers}
The CT column of Table~\ref{tab:pota_adaptation} compares Stage I + CT against Original + CT on 172 CEC instances. Table~\ref{tab:pota_a2m_suites} reports suite-level comparisons and Calls, the pooled fraction of post-initialization batches generated by the Stage I policy. All four adapted policies achieve more wins than losses across the full CEC evaluation, with LES attaining 71/45/56. The policy changes influence subsequent cooperative search through shared population updates.

\subsubsection{Cross-Environment Evaluation of Adapted Policies}
\label{sec:cross_environment}
To examine the search capabilities acquired from different training environments, we evaluate the independently and cooperatively adapted A2M policies under the same deployment configurations. A2M-only uses constraint handling without PG proposals; CT uses the cooperative search environment. Table~\ref{tab:pota_cross_deployment} compares each adapted policy with Original and with the other adapted policy. The cooperatively adapted policy achieves 82/59/31 in A2M-only search and 64/51/57 within CT against the independently adapted policy. These comparisons complement the system-level evaluation in Section~\ref{sec:a2m_only_training} by evaluating the policies within common search environments.

\subsubsection{Standalone Deployment of Adapted Policies}
To examine changes in the acquired search strategy independently of CT, we deploy Original and Stage I in objective-driven standalone search, with the learned policy as the sole proposal mechanism and without explicit constraint handling. All four Stage I policies achieve more wins than losses against Original (Table~\ref{tab:pota_adaptation}), including 92 wins for both A2M and POM.

\subsubsection{Continued Adaptation on Challenging Problems}
Stage II continues adaptation from Stage I, which also provides the fixed reference policy. The training set comprises 26 challenging CEC instances from 11 function families with the lowest feasibility rates across dimensions: CEC2006 F10/F20/F21/F22, CEC2010 F05/F11/F12 at both dimensions, and CEC2017 F17/F19/F26/F28 at all four dimensions. Four rollouts per instance yield 26 scheduled training groups, 104 rollouts and $78.4\times10^6$ training rollout FEs. For both A2M and POM, 10 of the 26 training groups yield nonzero trajectory advantages, with 12 and 10 Adam steps recorded, respectively. The evaluation covers the 146 instances from function families excluded from Stage II training (20 CEC2006, 30 CEC2010 and 96 CEC2017). The Continued column of Table~\ref{tab:pota_adaptation} compares Stage II with Stage I. All four policies achieve positive win balances on these held-out function families.

\subsection{Overall Performance and Scalability}
\label{sec:overall_performance}

We evaluate the Stage I A2M policy within CT (POTA-A2M) against established constrained optimizers on the main CEC benchmarks, higher-dimensional CEC2010 instances and large-scale constrained tasks. Appendix~\ref{sec:app_bbob} reports the evaluation on BBOB-constrained. Together these benchmarks examine reuse of the adapted policy across problem families and decision dimensions.

\subsubsection{Performance on the CEC Benchmarks}
Table~\ref{tab:POTA25_overall} complements Table~\ref{tab:icml_ranks} with suite-specific FR and +/-/=. The corresponding instance-level objective and feasibility statistics are reported in Tables~\ref{tab:app_cec2006_objective}--\ref{tab:app_cec2017100d_feasibility_continued}.

\begin{table*}[!t]
\centering
\caption{Overall performance on 172 CEC problem instances. AR, FR (\%) and +/-/= of POTA-A2M against each comparator.}
\label{tab:POTA25_overall}
\footnotesize
\setlength{\tabcolsep}{3pt}
\renewcommand{\arraystretch}{1.08}
\begin{tabular}{@{}lccccccccccc@{}}
\toprule
\multirow{2}{*}{\textbf{Algorithm}} & \multicolumn{2}{c}{\textbf{All CEC (172)}} & \multicolumn{3}{c}{\textbf{CEC2006 (24)}} & \multicolumn{3}{c}{\textbf{CEC2010 (36)}} & \multicolumn{3}{c}{\textbf{CEC2017 (112)}} \\
\cmidrule(lr){2-3}\cmidrule(lr){4-6}\cmidrule(lr){7-9}\cmidrule(lr){10-12}
& AR $\downarrow$ & +/-/= & AR $\downarrow$ & +/-/= & FR $\uparrow$ & AR $\downarrow$ & +/-/= & FR $\uparrow$ & AR $\downarrow$ & +/-/= & FR $\uparrow$ \\
\midrule
$\epsilon$MAg-ES & \underline{4.770} & 75/67/30 & 4.083 & 11/6/7 & 89.500 & 5.306 & 22/12/2 & \underline{96.778} & \underline{4.746} & 42/49/21 & \textbf{83.429} \\
SAPDE & 4.797 & 87/67/18 & 4.750 & 12/5/7 & 75.167 & \underline{4.806} & 16/18/2 & 85.222 & 4.804 & 59/44/9 & 65.929 \\
RDEx & 5.468 & 99/49/24 & 5.458 & 14/5/5 & 82.833 & 5.778 & 24/12/0 & 94.333 & 5.371 & 61/32/19 & 79.179 \\
C2oDE & 5.529 & 101/43/28 & \underline{3.417} & 9/5/10 & \textbf{91.667} & 5.306 & 22/13/1 & 88.889 & 6.054 & 70/25/17 & 76.357 \\
LSHADE44 & 5.794 & 91/55/26 & 3.625 & 8/7/9 & 91.333 & 7.444 & 25/10/1 & 92.333 & 5.728 & 58/38/16 & 80.679 \\
RDE26 & 5.840 & 111/43/18 & 5.625 & 17/3/4 & 78.667 & 6.056 & 28/8/0 & 89.889 & 5.817 & 66/32/14 & 75.071 \\
CL-SRDE & 6.102 & 110/44/18 & 7.083 & 17/4/3 & 74.167 & 6.250 & 27/9/0 & 94.333 & 5.844 & 66/31/15 & 77.500 \\
AMaOTCO & 6.169 & 103/46/23 & 4.458 & 10/7/7 & \textbf{91.667} & 7.194 & 26/10/0 & 79.778 & 6.205 & 67/29/16 & 73.714 \\
DAS-DE & 6.840 & 127/28/17 & 6.458 & 17/4/3 & 87.333 & 6.167 & 21/14/1 & 90.333 & 7.138 & 89/10/13 & 69.179 \\
COCC-DE & 7.660 & 126/31/15 & 9.625 & 22/1/1 & 49.167 & 6.639 & 22/13/1 & 86.556 & 7.567 & 82/17/13 & 61.571 \\
\midrule
\textbf{POTA-A2M} & \textbf{4.015} & -- & \textbf{2.958} & -- & \underline{91.500} & \textbf{4.306} & -- & \textbf{98.444} & \textbf{4.147} & -- & \underline{82.000} \\
\bottomrule
\end{tabular}
\end{table*}

POTA-A2M achieves the lowest AR on each CEC suite and across all 172 instances, with an overall AR of 4.015. Its FR is 91.5\% on CEC2006, 98.44\% on CEC2010 and 82.0\% on CEC2017. These results characterize the constrained search performance of the adapted policy across diverse objective and constraint landscapes.

\subsubsection{Performance at Higher Dimensions}
Table~\ref{tab:pota_hd} supplements Table~\ref{tab:icml_ranks} with FR on the five high-dimensional CEC2010 functions at each of 200D and 500D. Tables~\ref{tab:app_cec2010200d_objective}--\ref{tab:app_cec2010500d_feasibility} report the individual results.

\begin{table}[!htb]
\centering
\caption{Performance on high-dimensional CEC2010 problems. AR, FR (\%) and +/-/= of POTA-A2M against each comparator.}
\label{tab:pota_hd}
\footnotesize
\setlength{\tabcolsep}{3pt}
\renewcommand{\arraystretch}{1.08}
\begin{tabular*}{\linewidth}{@{\extracolsep{\fill}}lcccccc@{}}
\toprule
\multirow{2}{*}{\textbf{Algorithm}} & \multicolumn{3}{c}{\textbf{200D}} & \multicolumn{3}{c}{\textbf{500D}} \\
\cmidrule(lr){2-4}\cmidrule(lr){5-7}
& AR $\downarrow$ & +/-/= & FR $\uparrow$ & AR $\downarrow$ & +/-/= & FR $\uparrow$ \\
\midrule
C2oDE~\citep{wang2019c2ode} & \underline{3.800} & 5/0/0 & \textbf{100.000} & 3.800 & 4/1/0 & \textbf{100.000} \\
$\epsilon$MAg-ES~\citep{hellwig2018mages} & 4.000 & 3/2/0 & \textbf{100.000} & \underline{3.400} & 3/2/0 & \textbf{100.000} \\
SAPDE~\citep{pan2025stage} & 5.200 & 5/0/0 & \textbf{100.000} & 6.200 & 5/0/0 & \textbf{100.000} \\
COCC-DE~\citep{xu2021coccde} & 5.600 & 5/0/0 & \textbf{100.000} & 6.400 & 5/0/0 & \textbf{100.000} \\
RDE26 & 5.800 & 5/0/0 & \textbf{100.000} & 6.400 & 5/0/0 & \textbf{100.000} \\
RDEx~\citep{tao2026rdexcsop} & 7.000 & 5/0/0 & \textbf{100.000} & 6.400 & 5/0/0 & \textbf{100.000} \\
CL-SRDE~\citep{stanovov2024clsrde} & 7.400 & 5/0/0 & \textbf{100.000} & 6.600 & 5/0/0 & \textbf{100.000} \\
DAS-DE~\citep{huang2024dasde} & 7.400 & 5/0/0 & \underline{80.000} & 8.000 & 5/0/0 & 60.000 \\
AMaOTCO~\citep{li2025amaotco} & 8.000 & 5/0/0 & 66.667 & 8.800 & 5/0/0 & \underline{80.000} \\
LSHADE44~\citep{polakova2017lshade44} & 10.400 & 5/0/0 & \textbf{100.000} & 8.200 & 4/1/0 & \textbf{100.000} \\
\midrule
\textbf{POTA-A2M} & \textbf{1.400} & -- & \textbf{100.000} & \textbf{1.800} & -- & \textbf{100.000} \\
\bottomrule
\end{tabular*}
\end{table}

POTA-A2M achieves ARs of 1.400 and 1.800 at 200D and 500D, respectively. All its runs return feasible solutions, and its positive win balances against the ten comparators characterize objective-search performance at dimensions beyond those used during Stage I.

\subsubsection{Large-Scale Constrained Optimization}
Table~\ref{tab:POTA_lsc_complete_selected7} supplements Table~\ref{tab:icml_ranks} with FR on the 12 LSC tasks at 900D or 1000D. Tables~\ref{tab:app_lsc_objective} and~\ref{tab:app_lsc_feasibility} report the individual results.

\begin{table}[!htb]
\centering
\caption{Performance on 12 LSC tasks. AR, FR (\%) and +/-/= of POTA-A2M against each comparator.}
\label{tab:POTA_lsc_complete_selected7}
\footnotesize
\setlength{\tabcolsep}{8pt}
\renewcommand{\arraystretch}{1.08}
\begin{tabular}{@{}lccc@{}}
\toprule
\textbf{Algorithm} & AR $\downarrow$ & +/-/= & FR $\uparrow$ \\
\midrule
C2oDE~\citep{wang2019c2ode} & \underline{3.250} & 7/5/0 & \textbf{63.889} \\
SAPDE~\citep{pan2025stage} & 3.333 & 7/5/0 & 36.111 \\
CL-SRDE~\citep{stanovov2024clsrde} & 4.000 & 8/4/0 & 50.000 \\
LSHADE44~\citep{polakova2017lshade44} & 4.833 & 9/3/0 & 41.667 \\
$\epsilon$MAg-ES~\citep{hellwig2018mages} & 4.917 & 7/5/0 & 41.667 \\
DAS-DE~\citep{huang2024dasde} & 5.667 & 10/2/0 & 27.778 \\
COCC-DE~\citep{xu2021coccde} & 6.833 & 10/2/0 & 25.000 \\
\midrule
\textbf{POTA-A2M} & \textbf{3.167} & -- & \underline{58.333} \\
\bottomrule
\end{tabular}
\end{table}

POTA-A2M achieves the lowest AR of 3.167 among the eight compared methods, with an FR of 58.33\% and more wins than losses against every comparator. The results extend the evaluation of cooperative search with the same adapted policy to 900D and 1000D.
\input{pota_appendix_2}
\end{document}